%% file: main.tex
\pdfoutput=1
\documentclass[10pt,twocolumn,letterpaper]{article}

\usepackage{preprint}

\input{preamble}

\definecolor{linkblue}{rgb}{0.21,0.49,0.74}
\usepackage[pagebackref,breaklinks,colorlinks,allcolors=linkblue]{hyperref}
\hypersetup{pdftitle={AGI-Coop: A Real-World Air-Ground-Infrastructure Cooperative Perception Dataset},
  pdfauthor={Tianheng Zhu, Yumeng Bai, Zhenhao Wang, Ismaila A. Olaniyi, Zichong Yang, Juntong Peng, Vamsi K. Bandaru, Mario A. Romero, Jiayu Zhu, Gengyue Han, Wangzhi Li, Yongkang Li, Yilin Wang, Jinha Jung, Andrew Tarko, Ziran Wang, Yiheng Feng}}
\usepackage{stfloats}

\title{AGI-Coop: A Real-World Air-Ground-Infrastructure Cooperative Perception Dataset}

\author{%
Tianheng Zhu\textsuperscript{1} \quad
Yumeng Bai\textsuperscript{1} \quad
Zhenhao Wang\textsuperscript{1} \quad
Ismaila A. Olaniyi\textsuperscript{1} \\
Zichong Yang\textsuperscript{2} \quad
Juntong Peng\textsuperscript{3} \quad
Vamsi K. Bandaru\textsuperscript{1} \quad
Mario A. Romero\textsuperscript{1} \\
Jiayu Zhu\textsuperscript{1} \quad
Wangzhi Li\textsuperscript{1} \quad
Gengyue Han\textsuperscript{1} \quad
Yongkang Li\textsuperscript{1} \quad
Yilin Wang\textsuperscript{1} \\
Jinha Jung\textsuperscript{1} \quad
Andrew Tarko\textsuperscript{1} \quad
Ziran Wang\textsuperscript{1} \quad
Yiheng Feng\textsuperscript{1,*} \\[0.8em]
{\normalsize \textsuperscript{1}Lyles School of Civil and Construction Engineering, Purdue University} \\
{\normalsize \textsuperscript{2}School of Mechanical Engineering, Purdue University} \\
{\normalsize \textsuperscript{3}Elmore Family School of Electrical and Computer Engineering, Purdue University} \\[0.4em]
{\normalsize \textsuperscript{*}Corresponding author: \texttt{feng333@purdue.edu}}%
}

\begin{document}
\maketitle
\input{sec/0_abstract}
\input{sec/1_intro}
\input{sec/2_relatedworks}
\input{sec/3_dataset}
\input{sec/4_benchmark}
\input{sec/5_conlcusion}


{
    \small
    \bibliographystyle{ieeenat_fullname}
    \bibliography{main}
}

\input{sec/X_suppl}

\end{document}

%% file: preamble.tex
\usepackage{adjustbox}
\usepackage{multirow}
\usepackage{cuted}
\usepackage{caption}

%% file: sec/0_abstract.tex
\begin{strip}
    \centering
    \includegraphics[width=0.95\textwidth]{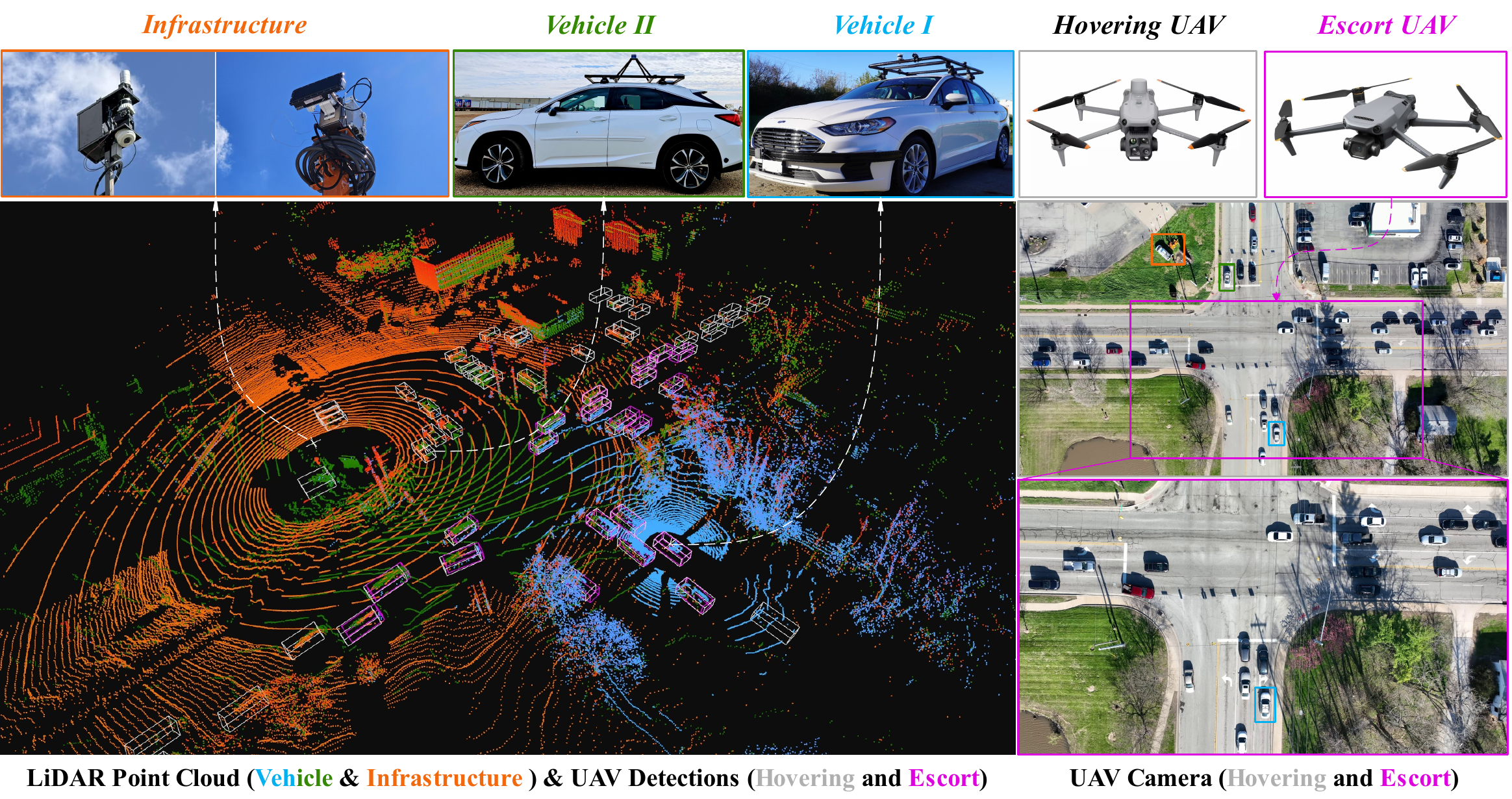}
    \captionsetup{hypcap=false}
    \captionof{figure}{Demonstration of data acquisition systems.
    The orange, green, and blue boxes in the UAV camera images
    represent the locations of the roadside infrastructure,
    instrumented vehicle~II, and instrumented vehicle~I,
    respectively.}
    \label{fig:overview}
\end{strip}

\begin{abstract}
Existing cooperative perception (CP) systems primarily rely on ground vehicles and roadside sensors, whose coverage is constrained by occlusions and fixed deployment locations.
Unmanned aerial vehicles (UAVs) are promising complements to ground agents by providing flexible bird's-eye viewpoints with broader coverage and reduced occlusions.
However, multimodal, multi-agent CP involving both ground and aerial sensing units remains underexplored.
To bridge this gap, we introduce AGI-Coop, the first real-world Air-Ground-Infrastructure CP dataset collected at a signalized urban intersection using two instrumented vehicles, one roadside infrastructure, and two UAVs operating in hovering and escort modes at different altitudes.
The dataset comprises 54K synchronized multi-agent frames with over 3.6M annotated 3D bounding boxes, including 163K LiDAR sweeps from three ground agents and 84K UAV images.
A photogrammetry-based alignment pipeline accurately registers UAV imagery with ground sensor observations in a shared metric frame.
We provide benchmarks of representative ground-level and air-ground CP methods across diverse agent configurations and fusion strategies.
Results highlight the strength of cooperative agents and the complementary benefits of UAV observations. A sample dataset of AGI-Coop is available at https://purr.purdue.edu/projects/cooperativepercep.
The full dataset and codebase will be publicly released upon publication.
\end{abstract}

%% file: sec/1_intro.tex
\section{Introduction}
\label{sec:intro}

Reliable perception is fundamental to autonomous driving and intelligent
transportation systems (ITS). Sensing capabilities of an individual
agent remain insufficient and sometimes constrained by occlusion and limited detection range. Cooperative perception (CP) mitigates these limitations by allowing
spatially distributed agents to share complementary observations. Existing
research has primarily focused on vehicle-to-vehicle (V2V) and
vehicle-to-infrastructure (V2I) cooperation
\cite{dairv2x,v2v4real,v2xreal,v2xradar}. V2V systems extend perception through
nearby connected vehicles, but their effectiveness depends on the
penetration rates and locations of participating vehicles. Meanwhile, vehicle-mounted perception sensors operate close to the road surface, which are more susceptible to occlusions. Infrastructure sensors
provide more stable and elevated observations, so that V2I-based CP can effectively mitigate occlusion, which is critical in complex driving scenarios such as urban intersections. However, roadside sensors require permanent installation and are restricted to fixed locations.

Unmanned aerial vehicles (UAVs) introduce a more flexible collaboration paradigm. Their bird's-eye view (BEV) provides broader coverage and reduce the occlusions by a great margin. More importantly, UAVs can be deployed on
demand, repositioned as traffic conditions change, operated at adjustable
altitudes and speeds, and not limited by road network topology and congestion. A UAV can hover over a study site to provide persistent coverage, patrol a
predefined route to monitor a broader area, or escort a ground vehicle to extend
perception along its route. It can therefore
serve as either a complementary sensing platform to existing V2X systems or a flexible alternative
to fixed infrastructure when permanent deployment is unavailable or
damaged (e.g., during a disaster) ~\cite{gao2025airv2x,hou2026agc}.

As a result, air-ground CP has attracted growing interest from recent studies.
V2U-COO, Griffin, AirV2X, OPV2V-Air, and VVSim provide simulation-based environments
for studying air-ground cooperation
\cite{wang2025avcpnet,wang2026griffin,gao2025airv2x,wu2026opencood,zhu2026vvsim}.
AGC-Drive and V2U4Real further introduce synchronized real-world observations
from UAVs and instrumented vehicles
\cite{hou2026agc,li2026v2u4real}. Despite recent progress, existing benchmark datasets leave two practical gaps. First, vision-based CP has been evaluated primarily in
simulation and remains insufficiently explored in real-world settings.
Moreover, existing real world datasets center on vehicle-UAV pairs and do not jointly incorporate roadside infrastructure. Consequently, real-world cooperation between aerial imagery and heterogeneous ground sensors, especially across vehicle, infrastructure, and UAV, remains underexplored.

To address these gaps, we present \textbf{AGI-Coop}, a real-world
\textbf{A}ir-\textbf{G}round-\textbf{I}nfrastructure \textbf{Coop}erative perception dataset collected using two instrumented vehicles, one roadside sensing unit, and two camera-equipped UAVs (Figure~\ref{fig:overview}).
The UAVs operate in two complementary modes: a hovering UAV provides persistent
coverage of the study area, while an escort UAV follows an instrumented
vehicle to capture mobile aerial observations. AGI-Coop enables controlled evaluation
of V2V, V2I, vehicle-to-UAV (V2U), and full V2I2U cooperation. We benchmark early-, intermediate-, and late-fusion methods under conventional ground-agent configurations (V2V and V2I). We further evaluate UAV-assisted configurations (V2U and V2I2U) through both intermediate fusion of UAV image and ground LiDAR features and late fusion of UAV-derived detections.

A sample dataset of AGI-Coop is available at https://purr.purdue.edu/projects/cooperativepercep.
The full dataset and codebase will be publicly released to facilitate future research in CP, autonomous driving, and air-ground collaboration.

Our main contributions are summarized as follows:

\begin{itemize}
    \item We introduce AGI-Coop, a real-world CP dataset
    that jointly captures vehicles, roadside infrastructure,
    and UAVs across camera, LiDAR, and radar modalities.

    \item We establish a common metric frame for heterogeneous
    air-ground observations through a photogrammetry-based alignment pipeline so that UAV observations can be registered to the shared map frame where ground sensor measurements are represented.

    \item We provide cooperative 3D detection benchmarks across V2V, V2I, V2U, and V2I2U configurations. The benchmarks compare representative fusion methods and quantify the value of aerial observations under different combinations of ground agents.
\end{itemize}

%% file: sec/2_relatedworks.tex
\section{Related Work}
\label{sec:related}

\begin{table*}[t]
  \centering
  \caption{Comparison of representative CP datasets,
  grouped by whether they incorporate aerial agents.}
  \label{tab:datasets}
  \setlength{\tabcolsep}{3.2pt}
  \renewcommand{\arraystretch}{1.08}
  \footnotesize
  \begin{adjustbox}{max width=\textwidth}
  \begin{tabular}{lccclcllrr}
    \hline
    Dataset & Year & Source & Agents & UAV operation & Altitude (m) &
    Modalities & Cooperative mode & Frames & 3D boxes \\
    \hline

    \multicolumn{10}{l}{\textit{Ground-level cooperative perception}} \\

    OPV2V~\cite{opv2v}
      & 2022 & Sim.
      & 2--7\,V & -- & -- & L, C
      & V2V & 11.5K & 233K \\

    DAIR-V2X-C~\cite{dairv2x}
      & 2022 & Real
      & 1\,V\,+\,1\,I & -- & -- & L, C
      & V2I & 39K & 464K \\

    V2V4Real~\cite{v2v4real}
      & 2023 & Real
      & 2\,V & -- & -- & L, C
      & V2V & 20K & 240K \\

    RCooper~\cite{rcooper}
      & 2024 & Real
      & Multiple I & -- & -- & L, C
      & I2I & 30K & N/R \\

    TUMTraf-V2X~\cite{tumtrafv2x}
      & 2024 & Real
      & 1\,V\,+\,1\,I & -- & -- & L, C
      & V2I & 2K & 29.3K \\

    V2X-Real~\cite{v2xreal}
      & 2024 & Real
      & 2\,V\,+\,2\,I & -- & -- & L, C
      & VC, IC, V2V, I2I & 33K & 1.2M \\

    V2X-Radar~\cite{v2xradar}
      & 2025 & Real
      & 1\,V\,+\,1\,I & -- & -- & L, C, R
      & V2I & 20K & 350K \\

    CATS-V2V~\cite{catsv2v}
      & 2026 & Real
      & 2\,V & -- & -- & L, C
      & V2V & 60K & N/R \\

    \hline
    \multicolumn{10}{l}{\textit{Air--ground cooperative perception}} \\

    AGC-Drive~\cite{hou2026agc}
      & 2025 & Real
      & 2\,V\,+\,1\,U & escort & 15-20 & L, C
      & V2V, V2U & 80K & 720K \\

    AirV2X~\cite{gao2025airv2x}
      & 2025 & Sim.
      & up to 5\,V\,+\,5\,I\,+\,5\,U & hover/patrol/escort & 60-105 & L, C
      & V2V, V2I, V2U, V2I2U & 121K & 1.96M \\

    V2U-COO~\cite{wang2025avcpnet}
      & 2025 & Sim.
      & 1\,V\,+\,2\,U & escort & 70, 80 & C
      & V2U & 9.3K & N/R \\

    Griffin~\cite{wang2026griffin}
      & 2026 & Sim.
      & 1\,V\,+\,1\,U & free-moving & 20-60 & L, C
      & V2U & 37.7K & 915K \\

    OPV2V-Air~\cite{wu2026opencood}
      & 2026 & Sim.
      & up to 7\,V\,+\,7\,U & N/R & 50 & L, C
      & V2V2U & N/R & N/R \\

    V2U4Real~\cite{li2026v2u4real}
      & 2026 & Real
      & 1\,V\,+\,1\,U & escort & 50 & L, C
      & V2U & 56K & 700K \\

    VVSim~\cite{zhu2026vvsim}
      & 2026 & Sim.
      & multiple V\,+\,U & hover/cyclic/escort & N/R & L, C
      & V2V, V2V2U & 61K & 986K \\

    \textbf{Ours}
      & \textbf{--} & \textbf{Real}
      & \textbf{2\,V\,+\,1\,I\,+\,2\,U} & \textbf{hover + escort} & \textbf{70, 122} & \textbf{L, C, R}
      & \textbf{V2V, V2I, V2U, V2I2U} & \textbf{54.7K$^{\ast}$} & \textbf{3.67M$^{\ast}$} \\

    \hline
  \end{tabular}
  \end{adjustbox}

  \vspace{2pt}
  \parbox{0.98\textwidth}{\scriptsize
  \textit{Agents}: V = vehicle, I = roadside infrastructure, U = UAV.
    \textit{UAV operation}: hover = stationary, patrol = predefined
    route, escort = vehicle-following, cyclic = periodic flight
    (VVSim), and free-moving = unspecified non-stationary flight.
    \textit{Altitude}: meters above ground level (AGL);
    N/R = not reported.
    \textit{Modalities}: L = LiDAR, C = camera, R = radar.
    \textit{Frames/3D boxes}: dataset-reported totals; frames
    denote LiDAR scans or synchronized samples.
    Ours comprises synchronized frames at 10~Hz (163K LiDAR
    sweeps and 84K UAV images).
    $^{\ast}$6.1K frames (401K boxes) with 3 ground agents
    operating simultaneously are manually annotated;
    the remainder are auto-labeled.
    \textit{Cooperative modes}: VC/IC = vehicle-/infrastructure-
    centric; V2V, V2I, I2I, V2U, V2V2U, and V2I2U indicate
    participating agent combinations.}
\end{table*}

\subsection{Ground-Level Cooperative Perception Datasets}

Early cooperative-perception benchmarks were predominantly simulation based.
OPV2V~\cite{opv2v} coupled CARLA with OpenCDA to construct multi-vehicle
scenes, while V2X-Sim~\cite{v2xsim} and V2XSet~\cite{v2xvit} expanded the
setting to heterogeneous vehicle and infrastructure agents. Although simulated datasets enable comparisons with controllable uncertainties and complete annotations, they do not fully capture the calibration errors, localization uncertainty, temporal offsets, sensor artifacts, and
traffic conditions encountered in real deployments.

Subsequent real world datasets cover several complementary collaboration
topologies. V2V4Real~\cite{v2v4real} provides synchronized LiDAR and camera
observations from two connected vehicles, while CATS-V2V~\cite{catsv2v} extends real world V2V perception to adverse weather, illumination, and traffic conditions. DAIR-V2X~\cite{dairv2x} establishes
vehicle-to-infrastructure (V2I) cooperative 3D detection at instrumented
intersections, and V2X-Seq~\cite{v2xseq} extends this setting with temporal
annotations for cooperative tracking and forecasting. TUMTraf-V2X
\cite{tumtrafv2x} provides densely annotated vehicle-infrastructure data,
whereas RCooper~\cite{rcooper} studies cooperation among multiple roadside
sensing units. V2X-Real~\cite{v2xreal} further combines multiple vehicles and
infrastructure sites and supports vehicle-centric, infrastructure-centric,
V2V, and I2I benchmarks. While most existing datasets rely primarily on LiDAR and cameras,
V2X-Radar~\cite{v2xradar} expands the modality by introducing 4D radar
into a vehicle-infrastructure configuration.

Despite their diversity, these datasets restrict sensing to vehicle-mounted or roadside viewpoints.  Although such agent combinations extend sensing range and reduce local blind spots, their fixed or near-ground viewpoints still limits coverage and often produces correlated occlusions. Aerial agents provide geometrically
complementary viewpoints and less occluded detections from a BEV. Furthermore, their mobility, adjustable altitude, and flexible deployment enable on-demand sensing, adaptive viewpoint selection, and wide area coverage beyond the reach of conventional ground vehicles or infrastructures. By combining aerial, vehicle-mounted, and roadside agents within a unified collection scheme, our dataset expands the CP setting and supports controlled evaluation of different collaboration configurations.

\subsection{Air-Ground Cooperative Perception Datasets}

UAV first demonstrated the value of overhead sensing through processed trajectory datasets. Datasets such as highD~\cite{highd}, inD~\cite{ind}, rounD~\cite{round}, exiD~\cite{exid}, and CitySim~\cite{citysim} extract accurate vehicle trajectories from BEV video footage across highways, intersections, roundabouts, ramps, and other road types. Without synchronized onboard or roadside sensor streams, they primarily support traffic flow analysis, driving behavior modeling, and trajectory prediction rather than CP.

To investigate cooperation between UAVs and ground agents, several simulation-based datasets have been developed.
AVCPNet constructs the V2U-COO benchmark for camera-based UAV-vehicle
cooperation and studies cross-domain feature alignment and collaborative depth estimation~\cite{wang2025avcpnet}. Griffin introduces air-ground detection and tracking under varying UAV altitudes and evaluates robustness to
communication and localization errors~\cite{wang2026griffin}. AirV2X expands the agent configuration to vehicles, roadside units, and UAVs and includes hovering, patrolling, and escorting flight modes~\cite{gao2025airv2x}.
OpenCOOD-Air introduces the OPV2V-Air benchmark to study
altitude-induced domain gaps and spatial misalignment between aerial and ground representations~\cite{wu2026opencood}. VVSim provides a large-scale multimodal benchmark with synchronized vehicle and UAV observations across diverse traffic and weather conditions~\cite{zhu2026vvsim}. These simulated benchmarks
enable controlled evaluation of air-ground CP, but they may not realistically reproduce the noise and distortion of physical sensors, as well as alignment and synchronization errors.

A few real world air-ground CP datasets have been developed recently to narrow this gap. AGC-Drive collects
synchronized camera and LiDAR data from two vehicles and a LiDAR-equipped UAV
and benchmarks both V2V and vehicle-to-UAV perception~\cite{hou2026agc}.
V2U4Real pairs a moving ground vehicle with a moving UAV carrying LiDAR and a
downward-facing camera, supporting single-agent and cooperative 3D detection
and tracking~\cite{li2026v2u4real}. These datasets demonstrate the feasibility
of real world air-ground CP, but their released benchmarks
primarily center on mobile vehicle-UAV pairs and do not include roadside sensors.

Our dataset complements these efforts in two respects. First, it explicitly separates hovering and moving UAV operation modes. The hovering UAV provides persistent coverage of a fixed area, whereas a moving UAV extends spatial coverage while introducing larger pose variation and reduced temporal continuity.
Second, each scene synchronizes UAV imagery with two vehicle platforms, one roadside sensing unit in a common metric frame. This
configuration supports controlled V2V, V2I, V2U, and I2U evaluations, as well as a full V2I2U cooperation across camera, LiDAR, and radar modalities, which is not supported by any existing datasets. A comparison between our dataset and other representative datasets is shown in Table~\ref{tab:datasets}.

\subsection{Cooperative Perception Methods}
CP methods are commonly categorized according to the
representation exchanged among agents. Early fusion transforms and aggregates
raw sensor measurements such as LiDAR point cloud, preserving detailed
geometric evidence but incurring substantial communication and calibration
costs. Late fusion represents the industrial standard because it exchanges compact and explicit object-level predictions, which is therefore bandwidth efficient and easier to standardize, but its performance is bounded by the accuracy of the
individual agent detectors. Intermediate fusion shares learned features and has become the prevailing compromise between perception
accuracy and communication overhead. Representative intermediate fusion methods include
iterative inter-agent message passing in V2VNet~\cite{v2vnet},
attention-based BEV aggregation in V2X-ViT~\cite{v2xvit} and
CoBEVT~\cite{cobevt}, spatially selective communication in
Where2comm~\cite{where2comm}, and alignment mechanisms designed to mitigate
localization errors in CoAlign~\cite{coalign}. More recent frameworks such as
HEAL~\cite{heal} and STAMP~\cite{stamp} further consider heterogeneous agents
with different sensor configurations or feature encoders.

Air-ground cooperation differs from conventional ground-level collaboration because aerial agents offer distinct viewpoints, object scales, and spatial coverage. Camera-based methods such as AVCPNet~\cite{wang2025avcpnet}, Griffin \cite{wang2026griffin}, and OpenCOOD-Air~\cite{wu2026opencood} address these differences through BEV projection, cross-domain feature alignment, and altitude-aware spatial transformation. VVFormer~\cite{zhu2026vvsim} further integrates UAV image and vehicle LiDAR features through height-aware cross-view alignment and agent-aware attention. However, these methods are evaluated primarily in simulation, which remains idealized to noise and spatial alignment in reality. Existing real world air-ground benchmarks follow a different modality regime. AGC-Drive~\cite{hou2026agc} and V2U4Real~\cite{li2026v2u4real} release synchronized camera and LiDAR data, but their cooperative 3D detection benchmarks primarily fuse UAV and vehicle point clouds. AirV2X \cite{gao2025airv2x} similarly evaluates LiDAR-based cooperation in simulated vehicle-UAV-infrastructure configurations.

Although UAV-equipped LiDAR provides direct metric depth, its spatial coverage comes at the cost of resolution, as point density decreases with increasing flight altitude and sensing footprint. Indeed, AGC-Drive reports that the sparsity of its aerial point clouds limits their ability to provide fine-grained CP. Using higher-resolution LiDAR to mitigate this limitation, however, can impose greater size, weight, and power (SWaP) requirements.  We argue that high-resolution cameras can better exploit the benefits of UAVs by providing dense visual observations with substantially lower SWaP requirements, while their weakness in metric geometry can be complemented by ground LiDAR and Radar. Our dataset targets this underexplored setting by aligning aerial images with ground sensors in a common coordinate frame.

%% file: sec/3_dataset.tex
\section{AGI-Coop Dataset}
\label{sec:dataset}

\subsection{Sensor Specifications}
The dataset was collected using two instrumented vehicles, one roadside infrastructure, and two UAVs. Each vehicle carries a roof-mounted LiDAR, exterior cameras, and a GNSS/IMU system. The roadside infrastructure~\cite{tscan} integrates 32- and 64-beam LiDARs with complementary viewing angles, a video camera, and a long-range radar. Both UAVs use high-resolution cameras to record downward-facing 4K video footage. Detailed sensor models and specifications are provided in supplementary material.

\subsection{Data Collection}
As illustrated in Figure~\ref{fig:overview}, we collected the data at a signalized urban intersection. The roadside infrastructure was positioned at the northeast corner, while the two instrumented vehicles repeatedly traversed the intersection along predefined routes. By varying their maneuvers, such as left and right turns, straight movements, and stops at the traffic signal, we designed 30 distinct interactions, covering car-following, opposing approaches, simultaneous turns, crossing movements, and other coordinated vehicle encounters.
The UAVs operated in two complementary modes: the escort UAV followed Vehicle~I at an altitude of approximately
\(70\,\mathrm{m}\) (\(230\,\mathrm{ft}\)) above ground level to capture mobile aerial video, whereas
the hovering UAV remained approximately stationary at \(122\,\mathrm{m}\)
(\(400\,\mathrm{ft}\)) above the intersection to provide persistent overhead
coverage.
We define the hovering UAV's coverage footprint, a nearly rectangular area of
approximately \(175\,\mathrm{m} \times 100\,\mathrm{m}\), as the study area. Data collection was conducted continuously on a weekday afternoon and continued into the evening (3pm - 6pm), covering the complete duration of the evening peak traffic. After careful curation and synchronization, the dataset contains 54,724 synchronized multi-agent frames, with 163,053 LiDAR sweeps from the three ground agents and 84,052 UAV images (54,724 from hovering and 29,328 from escort).

\subsection{UAV Detection and Tracking}
\label{sec:uavdetection}
\begin{figure}[t]
  \centering
  \includegraphics[width=1\linewidth]{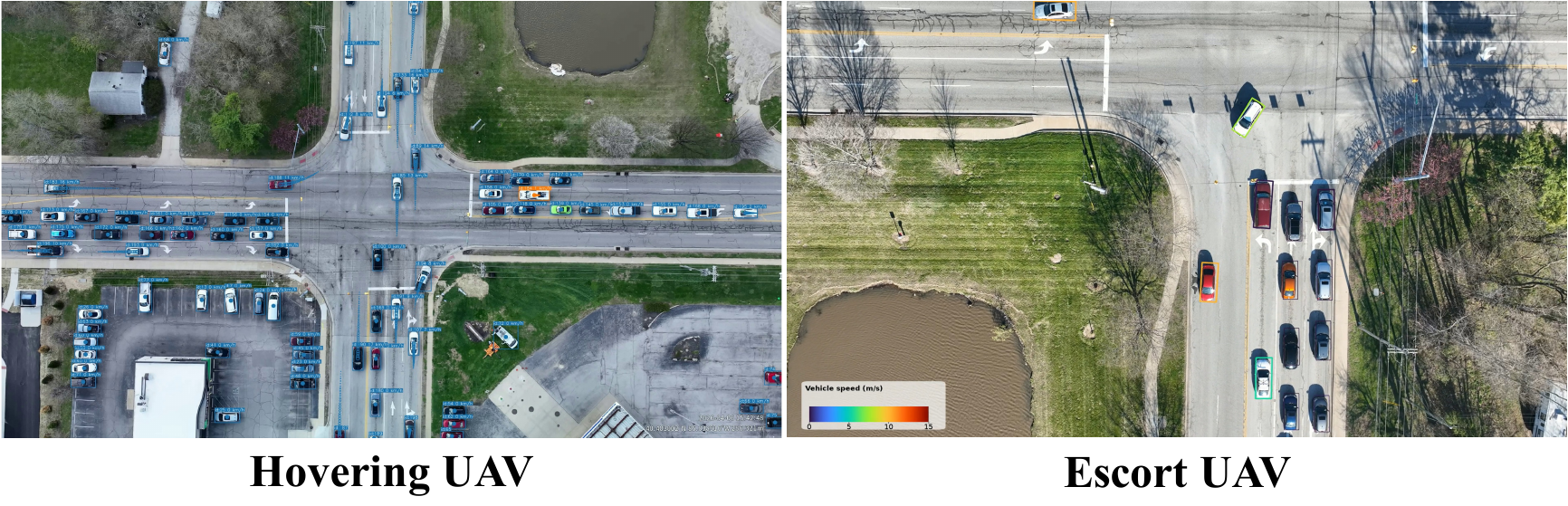}
  \caption{Illustration of UAV detections.}\label{fig:detection}
\end{figure}

To evaluate late-stage CP between UAVs and ground agents, we first extracted vehicle detections from UAV footage. For the hovering UAV, we use the Geo-Trax framework~\cite{fonod2025advanced}, which combines a pretrained YOLO detector~\cite{jocher2023ultralytics} with BoT-SORT multi-object tracking~\cite{aharon2022bot}. Each frame is registered to a master reference frame to mitigate the effects of UAV hovering instability. The resulting detections are shown in the left panel of Figure~\ref{fig:detection}.

Unlike the hovering UAV, the escort UAV undergoes continuous camera motion, requiring a time-varying image-to-map transformation to recover vehicle trajectories. We therefore adopt a telemetry-assisted, anchor-based registration method to minimize drift. Specifically, selected frames are registered to the site orthophoto at approximately 5s intervals, using UAV telemetry to constrain position and orientation. Transformations between anchor frames are interpolated based on UAV motion and heading changes. To ensure registration quality, vehicle detections are excluded from feature matching, and inconsistent transformations are corrected through similarity fitting~\cite{umeyama1991least} and validated against inter-frame visual odometry. Finally, tracked vehicle detections are projected into UTM coordinates using their corresponding frame-specific transformations for subsequent trajectory refinement.
The detections of the escort UAV are shown in the right panel of Figure~\ref{fig:detection}.

The raw tracks from both the hovering and escort UAV detection are further refined using a post-processing pipeline that denoises vehicle positions and dimensions, interpolates short detection gaps, and suppresses false positives. For moving vehicles, yaw is re-estimated from the motion trajectory because Geo-trax provides only axis-aligned yaws. The resulting per-frame vehicle state consists of a 2-D position $c_{\mathrm{uav}}=(x_{\mathrm{uav}}, y_{\mathrm{uav}})$, planar
dimensions $d_{\mathrm{uav}}=(L_{\mathrm{uav}}, W_{\mathrm{uav}})$, and a yaw angle.

\subsection{Coordinate System}

\begin{figure}[t]
  \centering
  \includegraphics[width=1\linewidth]{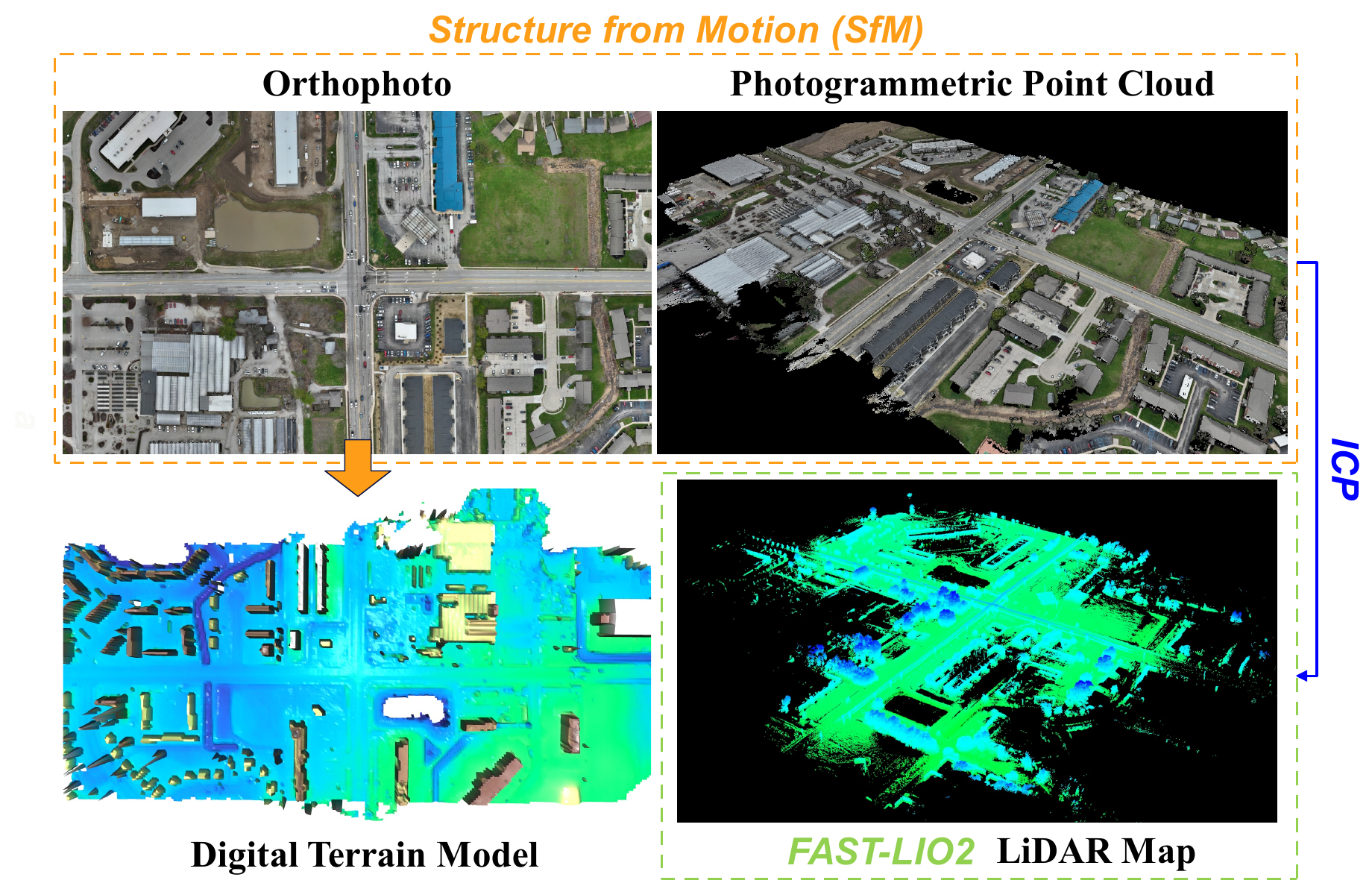}
  \caption{Illustration of the mapping products.}\label{fig:mapping}
\end{figure}

The sensor measurements and detections from all agents are expressed in a
shared map frame defined by a preconstructed FAST-LIO2 LiDAR map
\cite{fastlio2}, as shown in Figure~\ref{fig:mapping}. The LiDAR scans from the three ground agents are registered
to this map using GNSS-initialized iterative closest point (ICP)
\cite{besl1992icp}, yielding the rigid transformation from each LiDAR
coordinate frame to the shared map frame. In addition, the camera-to-LiDAR
extrinsic parameters of each ground agent are calibrated offline, allowing
camera observations to be transformed into the same map frame.

The UAV detections are aligned with the shared map frame through two mapping
products: an orthophoto and a photogrammetric point cloud (Figure~\ref{fig:mapping}). Both are generated
from overlapping UAV images of the study area using a structure-from-motion
(SfM)-based photogrammetry pipeline. A digital terrain model (DTM) is
derived from the point cloud to provide terrain elevation. Each UAV detection is first transformed from image coordinates to UTM coordinates using the orthophoto. Its ground elevation is then obtained from the DTM at the corresponding planar UTM location. The photogrammetric point cloud is registered to the LiDAR map using ICP, yielding a rigid
transformation from the UTM frame to the shared map frame. By composing these
transformations, the UAV observations are expressed in the shared map frame and
can subsequently be transformed into the sensor frames of the ground agents.

\subsection{Data Annotation}
Data annotations are initialized from the vehicle detections of the hovering drone and then refined using the combined point clouds of the two vehicles and the infrastructure. For each vehicle track, dimensions are first estimated from the temporally aggregated LiDAR points cropped around the corresponding detections to have a complete picture. The bounding box pose and dimensions are then refined frame by frame by human annotators whenever sufficient LiDAR evidence is available. Each annotation provides the vehicle’s 3D position $c_{GT}=(x_{GT}, y_{GT}, z_{GT})$, dimensions $(L_{GT},W_{GT},H_{GT})$, yaw angle, and class $(Car, Truck)$. Manual annotation is restricted to the 6,145 frames where all three ground agents operate simultaneously, yielding 400,563 3D bounding boxes. The remaining frames are automatically annotated using a learning-based adaptation of the Drones as Annotators (DAA) framework~\cite{zhu2026drones}. Trained on human-annotated frames, the framework achieves BEV APs of 95.8\% and 71.4\% at IoU 0.5 and 0.7 on the test split. DAA adds 3,273,636 3D boxes, 87.3\% of which achieve high confidence ($\geq 0.8$). All benchmark evaluations use manually annotated frames only.

%% file: sec/4_benchmark.tex
\section{Benchmark}
\subsection{Metrics}

We evaluate detection performance using average precision (AP) at multiple intersection-over-union (IoU) thresholds. Vehicle classes are not differentiated during evaluation. For consistency, instrumented vehicle \uppercase\expandafter{\romannumeral 1} is designated as the ego agent in all experiments. Predictions and annotations from all participating agents are transformed into the ego-vehicle frame before evaluation.

\subsection{Cooperative Perception Settings}
We evaluate two categories of CP: ground-level cooperation among vehicles and roadside infrastructure (V2V, V2I, and V2X involving all three ground agents), and air-ground cooperation incorporating UAV observations (V2U, V2V2U, V2I2U, and full V2X+UAV). Both categories cover standalone perception and multi-agent fusion strategies.

\begin{table*}[t]
  \centering
  \caption{Ground-level CP benchmarks on AGI-Coop. Average precision is computed with the BEV IoU (top) and the 3D IoU (bottom). The best and second-best results in each column are highlighted in \textbf{bold} and \underline{underlined}, respectively.}
  \label{tab:fusion_benchmark}
  \footnotesize
  \begin{adjustbox}{max width=\textwidth}
  \begin{tabular}{@{}l ccc ccc ccc@{}}
    \toprule
    \multirow{2}{*}{\textbf{Methods}} & \multicolumn{3}{c}{\textbf{V2V (Veh. \uppercase\expandafter{\romannumeral 1} + Veh. \uppercase\expandafter{\romannumeral 2})}} & \multicolumn{3}{c}{\textbf{V2I (Veh. \uppercase\expandafter{\romannumeral 1} + Infra.)}} & \multicolumn{3}{c}{\textbf{V2X (Veh. \uppercase\expandafter{\romannumeral 1} + Veh. \uppercase\expandafter{\romannumeral 2} + Infra.)}} \\
    \cmidrule(lr){2-4} \cmidrule(lr){5-7} \cmidrule(lr){8-10}
    & \textbf{AP@0.3} & \textbf{AP@0.5} & \textbf{AP@0.7} & \textbf{AP@0.3} & \textbf{AP@0.5} & \textbf{AP@0.7} & \textbf{AP@0.3} & \textbf{AP@0.5} & \textbf{AP@0.7} \\
    \midrule
    \multicolumn{10}{@{}l}{\textit{BEV AP}} \\
    No Fusion                & 36.22 & 29.84 & 13.06 & 36.22 & 29.84 & 13.06 & 36.22 & 29.84 & 13.06 \\
    Early Fusion             & 57.86 & 50.90 & \textbf{26.77} & 68.63 & 61.30 & 26.76 & 80.63 & \underline{74.93} & \textbf{41.92} \\
    Late Fusion              & \textbf{63.65} & \textbf{55.00} & \underline{25.20} & 78.85 & 66.60 & 28.26 & \underline{84.93} & 74.24 & 34.25 \\
    \cmidrule(lr){1-10}
    AttFusion$^{a}$          & 46.55 & 35.70 & 11.96 & 44.31 & 30.53 & 9.28 & 30.30 & 19.99 & 5.33 \\
    F-Cooper                 & 57.10 & 42.01 & 11.21 & 63.95 & 44.78 & 13.48 & 78.61 & 57.10 & 17.14 \\
    CoBEVT                   & 50.85 & 39.18 & 14.60 & 76.41 & 54.31 & 18.90 & 74.88 & 50.43 & 16.89 \\
    V2X-ViT$^{b}$            & 50.07 & 36.77 & 12.10 & 80.88 & 61.86 & 21.33 & 80.44 & 66.16 & 25.24 \\
    CoAlign                  & 60.62 & 49.83 & 24.08 & \underline{81.44} & \underline{69.91} & \underline{32.70} & 83.48 & 71.08 & 29.55 \\
    HEAL                     & \underline{63.04} & \underline{51.33} & 23.11 & \textbf{85.64} & \textbf{72.94} & \textbf{33.00} & \textbf{87.14} & \textbf{77.12} & \underline{38.88} \\
    \midrule
    \multicolumn{10}{@{}l}{\textit{3D AP}} \\
    No Fusion                & 34.26 & 22.86 & 2.31 & 34.26 & 22.86 & 2.31 & 34.26 & 22.86 & 2.31 \\
    Early Fusion             & 55.92 & \underline{42.74} & \textbf{8.17} & 66.48 & 48.97 & 4.32 & 79.12 & \textbf{66.68} & \textbf{11.12} \\
    Late Fusion              & \textbf{61.51} & \textbf{45.60} & \underline{7.07} & 76.62 & \underline{55.37} & 5.11 & \underline{83.03} & \underline{63.33} & \underline{8.90} \\
    \cmidrule(lr){1-10}
    AttFusion$^{a}$          & 40.26 & 22.43 & 1.51 & 39.68 & 20.94 & 1.11 & 24.33 & 11.01 & 1.06 \\
    F-Cooper                 & 47.86 & 23.40 & 1.80 & 54.13 & 26.45 & 2.35 & 71.89 & 36.09 & 1.96 \\
    CoBEVT                   & 44.60 & 26.43 & 4.23 & 72.42 & 41.14 & 5.66 & 70.44 & 36.20 & 4.64 \\
    V2X-ViT$^{b}$            & 43.92 & 24.55 & 2.82 & 60.22 & 29.87 & 2.60 & 70.45 & 36.54 & 4.49 \\
    CoAlign                  & 57.49 & 39.52 & 6.82 & \underline{78.63} & \textbf{57.10} & \underline{7.72} & 79.27 & 56.11 & 5.79 \\
    HEAL                     & \underline{58.41} & 37.68 & 5.66 & \textbf{82.56} & 55.28 & \textbf{8.45} & \textbf{83.33} & 52.22 & 3.89 \\
\bottomrule
  \end{tabular}
  \end{adjustbox}

  \vspace{2pt}
  \parbox{0.98\textwidth}{\scriptsize
  $^{a}$AttFusion suffers from attention collapse onto the ego vehicle due to its parameter-free attention mechanism and our separate-encoder implementation, which limit gradient updates to collaborating agents.
  $^{b}$With the infrastructure-agent flag of the original V2X-ViT}
\end{table*}

\subsection{Implementation Details}

We split the human-annotated frames into training and test splits at an approximately 80:20 ratio using non-overlapping, contiguous recording segments to minimize temporal data leakage. Ground-truth bounding boxes containing fewer than five LiDAR points across all three ground LiDAR are excluded from training and evaluation to ensure annotation reliability. All models are trained for 30 epochs with a batch size of 2 using the Adam optimizer, a weight decay of $10^{-4}$, and an initial learning rate of 0.002 (0.001 for CoBEVT and V2X-ViT), with multi-step learning-rate decay by a factor of 0.1. We evaluate the final checkpoint within an ego-centered region spanning $[-110.4, 110.4]$~m along both the $x$- and $y$-axes, restricted to the study area.

We benchmark four fusion strategies. No Fusion performs object detection on only the ego-vehicle LiDAR point clouds using PointPillars. Early Fusion is applied exclusively to ground-level cooperation due to its requirement for homogeneous sensor modalities. It transforms and concatenates point clouds from multiple agents into the ego-vehicle frame before processing them with a unified PointPillars network. Late Fusion independently generates detections from each agent, transforms them into the ego frame, and merges them through non-maximum suppression (NMS). Ground agents employ PointPillars for 3D detection, while UAV detections are obtained using the pipelines described in Section~\ref{sec:uavdetection}. Intermediate Fusion extracts agent-specific features, which are spatially aligned in the ego frame and aggregated using different fusion models. For ground-level cooperation, we adopt the OpenCOOD framework~\cite{opv2v} with separate PointPillars encoders for each agent to accommodate heterogeneous LiDAR configurations and viewpoints. For air-ground cooperation, we follow the released VVFormer \cite{zhu2026vvsim} implementation to fuse UAV image features with ground LiDAR features.

\subsection{Quantitative Results}
\subsubsection{Ground-level Cooperative Perception}
Table~\ref{tab:fusion_benchmark} compares representative fusion strategies under ground-level CP using BEV and 3D AP. Overall, no single strategy consistently dominates across cooperation settings and evaluation metrics. Late fusion achieves the highest BEV AP@0.5 under V2V cooperation (55.00\%), while intermediate fusion methods such as HEAL and CoAlign lead under several V2I and V2X settings. Under full V2X cooperation, HEAL achieves the highest BEV AP@0.5 (77.12\%), whereas early fusion leads at the stricter IoU threshold of 0.7 (41.92\%). Notably, V2I generally yields greater improvements than V2V, highlighting the broad coverage provided by roadside infrastructure. For instance, HEAL improves BEV AP@0.5 from 51.33\% under V2V to 72.94\% under V2I, alongside an increase in 3D AP@0.5 from 37.68\% to 55.28\%. However, incorporating additional agents does not always guarantee better performance due to increased sensor noise or competition among multiple agents, as CoAlign's BEV AP@0.7 decreases from 32.70\% under V2I to 29.55\% under V2X. These findings demonstrate the benefits and limitations of ground-level cooperation, motivating further investigation of complementary aerial viewpoints.

\begin{table*}[t]
  \centering
  \caption{Air-ground CP benchmarks on AGI-Coop. Average precision is computed with the BEV IoU. Parentheses indicate gains over the corresponding ground-only configurations. Bold indicates the best result in each column. -- denotes not applicable.}
  \label{tab:ag}
  \footnotesize
  \begin{adjustbox}{max width=\textwidth}
  \begin{tabular}{@{}l lll lll@{}}
    \toprule
    \multirow{2}{*}{\textbf{Cooperative Agents}} & \multicolumn{3}{c}{\textbf{Late Fusion}} & \multicolumn{3}{c}{\textbf{Intermediate Fusion (VVFormer)}} \\
    \cmidrule(lr){2-4} \cmidrule(lr){5-7}
    & \textbf{AP@0.3} & \textbf{AP@0.5} & \textbf{AP@0.7} & \textbf{AP@0.3} & \textbf{AP@0.5} & \textbf{AP@0.7} \\
    \midrule
    \multicolumn{7}{@{}l}{\textit{Escort UAV}} \\
    UAV only & 43.54 & 38.81 & 20.71 & -- & -- & -- \\
    V2U (Veh.~\uppercase\expandafter{\romannumeral 1} + UAV) & 62.77 \textcolor{gray}{\scriptsize(+13.3)} & 54.80 \textcolor{gray}{\scriptsize(+13.1)} & 30.16 \textcolor{gray}{\scriptsize(+11.2)} & 53.59 \textcolor{gray}{\scriptsize(+1.8)} & 46.46 \textcolor{gray}{\scriptsize(+0.1)} & 23.82 \textcolor{gray}{\scriptsize(+0.9)} \\
    V2V2U (Veh.~\uppercase\expandafter{\romannumeral 1} + Veh.~\uppercase\expandafter{\romannumeral 2} + UAV) & 81.55 \textcolor{gray}{\scriptsize(+4.6)} & 73.82 \textcolor{gray}{\scriptsize(+5.0)} & 42.71 \textcolor{gray}{\scriptsize(+10.0)} & 67.23 \textcolor{gray}{\scriptsize(+3.8)} & 60.46 \textcolor{gray}{\scriptsize(+2.7)} & 30.78 \textcolor{gray}{\scriptsize(+0.6)} \\
    V2I2U (Veh.~\uppercase\expandafter{\romannumeral 1} + Infra. + UAV) & 87.46 \textcolor{gray}{\scriptsize(+5.8)} & 78.17 \textcolor{gray}{\scriptsize(+7.6)} & 43.27 \textcolor{gray}{\scriptsize(+12.2)} & 83.06 \textcolor{gray}{\scriptsize(+2.7)} & 79.21 \textcolor{gray}{\scriptsize(+2.4)} & 45.22 \textcolor{gray}{\scriptsize(+0.4)} \\
    V2X+UAV (Veh.~\uppercase\expandafter{\romannumeral 1} + Veh.~\uppercase\expandafter{\romannumeral 2} + Infra. + UAV) & \textbf{91.84} \textcolor{gray}{\scriptsize(+2.5)} & \textbf{84.11} \textcolor{gray}{\scriptsize(+3.7)} & \textbf{49.22} \textcolor{gray}{\scriptsize(+10.2)} & \textbf{86.18} \textcolor{gray}{\scriptsize(+5.5)} & \textbf{82.16} \textcolor{gray}{\scriptsize(+5.0)} & \textbf{51.49} \textcolor{gray}{\scriptsize(+5.3)} \\
    \midrule
    \multicolumn{7}{@{}l}{\textit{Hovering UAV}} \\
    UAV only & 98.16 & 90.22 & 41.10 & -- & -- & -- \\
    V2U (Veh.~\uppercase\expandafter{\romannumeral 1} + UAV) & 98.38 \textcolor{gray}{\scriptsize(+62.2)} & 91.71 \textcolor{gray}{\scriptsize(+61.9)} & 49.26 \textcolor{gray}{\scriptsize(+36.2)} & \textbf{94.70} \textcolor{gray}{\scriptsize(+53.1)} & \textbf{92.43} \textcolor{gray}{\scriptsize(+56.3)} & \textbf{58.92} \textcolor{gray}{\scriptsize(+41.4)} \\
    V2V2U (Veh.~\uppercase\expandafter{\romannumeral 1} + Veh.~\uppercase\expandafter{\romannumeral 2} + UAV) & 98.65 \textcolor{gray}{\scriptsize(+35.0)} & 94.03 \textcolor{gray}{\scriptsize(+39.0)} & 56.78 \textcolor{gray}{\scriptsize(+31.6)} & 55.86 \textcolor{gray}{\scriptsize(+2.5)} & 49.86 \textcolor{gray}{\scriptsize(+2.1)} & 25.12 \textcolor{gray}{\scriptsize(+0.8)} \\
    V2I2U (Veh.~\uppercase\expandafter{\romannumeral 1} + Infra. + UAV) & 99.28 \textcolor{gray}{\scriptsize(+20.4)} & 95.48 \textcolor{gray}{\scriptsize(+28.9)} & 60.16 \textcolor{gray}{\scriptsize(+31.9)} & 76.85 \textcolor{gray}{\scriptsize(+3.0)} & 72.58 \textcolor{gray}{\scriptsize(+2.6)} & 40.03 \textcolor{gray}{\scriptsize($-$0.3)} \\
    V2X+UAV (Veh.~\uppercase\expandafter{\romannumeral 1} + Veh.~\uppercase\expandafter{\romannumeral 2} + Infra. + UAV) & \textbf{99.40} \textcolor{gray}{\scriptsize(+14.5)} & \textbf{96.39} \textcolor{gray}{\scriptsize(+22.1)} & \textbf{63.28} \textcolor{gray}{\scriptsize(+29.0)} & 78.44 \textcolor{gray}{\scriptsize(+4.4)} & 73.46 \textcolor{gray}{\scriptsize(+3.3)} & 43.46 \textcolor{gray}{\scriptsize(+2.9)} \\
    \bottomrule
  \end{tabular}
  \end{adjustbox}

  \vspace{2pt}
\end{table*}

\begin{figure*}[t]
  \centering
  \label{fig:qualitative}
  \includegraphics[width=1\textwidth]{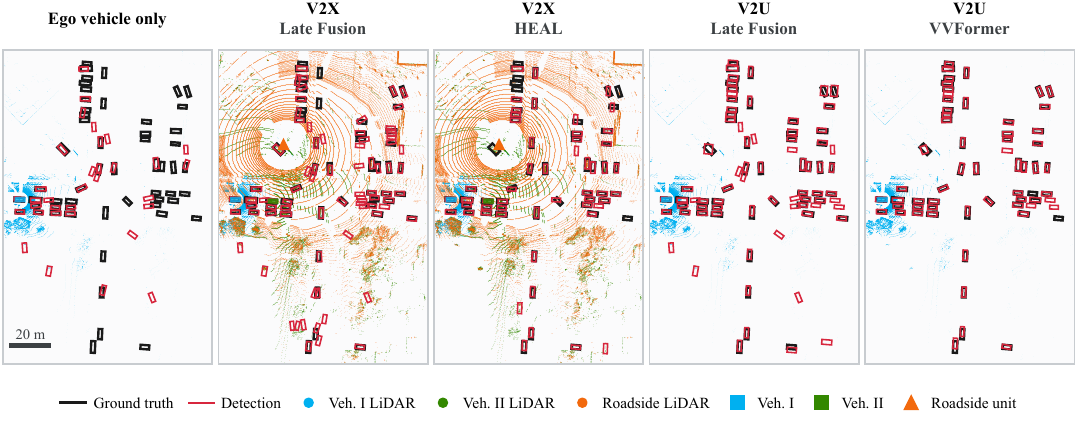}
  \caption{Qualitative comparison of air-ground-infrastructure cooperative perception}\label{fig:qualitative}
\end{figure*}

\subsubsection{Air-Ground Cooperative Perception}
Table~\ref{tab:ag} evaluates UAV-assisted cooperation using late fusion and VVFormer-based intermediate fusion. The gains in parentheses are measured against the corresponding ground-only configurations, using LiDAR-only late fusion and VVFormer without its image branch. Given the limited spatial coverage of the escort UAV, we adopt a smaller evaluation window of $[-55.2, 55.2]$~m along both axes.

For late fusion, since NMS relies on confidence scores to suppress overlapping detections, we assign a fixed confidence of 1 to UAV detections to prioritize them over ground LiDAR predictions. However, confidence scores should be carefully calibrated in practice to reflect detector reliability. The escort UAV improves BEV AP@0.5 by 13.1 points under V2U and 3.7 points under full V2X+UAV cooperation. Its gains diminish with additional ground agents, reflecting the substantial overlap between its mobile sensing coverage and ground observations. In contrast, the hovering UAV provides persistent coverage of the intersection, achieving 90.22\% AP@0.5 independently and improving full V2X cooperation by 22.1 points to 96.39\%. Comparing UAV-only perception with air-ground cooperation reveals benefits from ground agents at stricter IoU thresholds. For example, incorporating vehicle and roadside infrastructure into hovering-UAV perception (V2I2U) improves BEV AP@0.7 from 41.10\% to 60.16\%, while AP@0.3 increases only marginally from 98.16\% to 99.28\%. These results highlight the complementary strengths of aerial imagery and ground LiDAR in perception.

For intermediate fusion, VVFormer demonstrates substantial benefits from hovering-UAV imagery, improving ego-only BEV AP@0.5 by 56.3 points to 92.43\%. However, the contribution of UAV imagery drops sharply when additional LiDAR agents are introduced, with gains of only 2.1, 2.6, and 3.3 points under V2V2U, V2I2U, and V2X+UAV, respectively. This suggests a training-induced modality imbalance problem, where LiDAR features are more informative during early training and dominate the fusion process, limiting gradient updates to the image branch and weakening its contribution. One possible solution is to merge ground-agent point clouds before feature extraction to reduce competition between modalities. After merging, VVFormer achieves BEV AP@0.5 of 93.33\%, 90.24\%, and 92.26\% across the three configurations (detailed results are provided in supplementary material). These results highlight a key limitation of existing intermediate fusion models for multimodal air-ground perception: they typically support fusion between a single ground agent and a single aerial agent. Future research should focus on developing more scalable fusion models that effectively integrate the information of multiple ground and aerial agents while mitigating modality imbalance.

\subsection{Qualitative Analysis}
Figure~\ref{fig:qualitative} presents a qualitative comparison of ego-only, ground-level, and air-ground CP. Compared with ego-only detection, cooperative agents recover additional vehicles, particularly in regions with sparse LiDAR observations. However, late fusion produces more false positive detections, while the predictions of intermediate fusion methods such as HEAL and VVFormer are generally more consistent. Detailed analysis across all cooperation settings is provided in supplementary material.

%% file: sec/5_conlcusion.tex
\section{Conclusion and Discussion}\label{sec:conclusion}

We introduced AGI-Coop, a real-world air-ground-infrastructure CP dataset integrating two instrumented vehicles, one roadside sensing unit, and two UAVs operating in hovering and escort modes. By aligning heterogeneous sensor observations in a shared metric frame, AGI-Coop enables controlled evaluation of ground-level and UAV-assisted CP. Our benchmarks demonstrate the complementary benefits of aerial imagery and ground sensing while revealing challenges in sensor fusion across different modalities and viewpoints, particularly modality imbalance in intermediate fusion and confidence calibration in late fusion.

The AGI-coop dataset has great potential for developing and validating new methods across multiple research domains. The integration of aerial, infrastructure, and vehicle sensors is particularly valuable for investigating cross-view perception models and quantifying how viewing angle, sensing range, and occlusion affect perception performance. For autonomous driving research, this dataset enables systematic evaluation of the benefits of different cooperation settings and fusion techniques, including their impacts on downstream tasks such as trajectory planning. The dataset can also support CP-based ITS applications, such as traffic signal optimization, occlusion-aware collision warning, and traffic state estimation.

Several limitations remain. Data collection of AGI-Coop was restricted to a single urban intersection during one weekday evening peak, limiting environmental diversity. Moreover, only a subset of frames is manually annotated, while the remainder relies on automatic labeling. Future work will expand data collection and human-verified annotations while exploring more robust fusion strategies.

%% file: sec/X_suppl.tex
\clearpage
\maketitlesupplementary

\setcounter{section}{0}
\renewcommand{\thesection}{\Alph{section}}
\setcounter{table}{0}
\renewcommand{\thetable}{S\arabic{table}}
\setcounter{figure}{0}
\renewcommand{\thefigure}{S\arabic{figure}}
\renewcommand{\theHsection}{supp.\Alph{section}}
\renewcommand{\theHtable}{supp.\arabic{table}}
\renewcommand{\theHfigure}{supp.\arabic{figure}}

\section{Sensor Specifications}
\label{sec:supp_sensors}
Table~\ref{tab:sensor_specs} lists the sensors of the two instrumented vehicles, the roadside sensing unit, and the two UAVs summarized in Sec.3 of the main paper.

\begin{table*}[!b]
  \centering
  \caption{Sensor configuration of the air--ground--infrastructure
  CP system.}
  \label{tab:sensor_specs}
  \footnotesize

  \begin{tabular}{
    p{2.15cm}
    p{1.65cm}
    p{3.00cm}
    p{8.45cm}}
    \hline
    Platform & Sensor & Model & Specifications and configuration \\
    \hline

    Veh.~I
      & LiDAR
      & Ouster OS1-64
      & 64 beams; \(360^\circ\) horizontal and
        \(45^\circ\) vertical FoV; up to 120\,m range \\

    Veh.~I
      & Camera
      & Lucid Triton RGB
      & Roof-mounted exterior RGB camera \\

    Veh.~I
      & Radar
      & Continental ARS 408-21
      & 250\,m maximum sensing range; horizontal FoV up to \(\pm60^\circ\) \\

    Veh.~I
      & GNSS
      & OxTS OEM1000
      & RTK-enabled GNSS receiver for vehicle localization and timing \\

    Veh.~I
      & GPS/IMU
      & Xsens MTi
      & Integrated GPS/IMU for vehicle orientation and motion estimation \\
    \hline

    Veh.~II
      & LiDAR
      & Velodyne VLP-32C
      & 32 beams; \(360^\circ\) horizontal and
        \(40^\circ\) vertical FoV; up to 200\,m range\\

    Veh.~II
      & Front camera
      & Mako G-319C
      & Front-facing RGB camera with a Sony IMX265 sensor \\

    Veh.~II
      & Rear camera
      & Logitech C920x
      & Rear-facing RGB camera \\

    Veh.~II
      & Radar
      & Aptiv ESR 2.5
      & 174\,m maximum sensing range; approximately
        \(\pm10^\circ\) FoV \\

    Veh.~II
      & GNSS
      & NovAtel Level 2.5 Kit
      & GNSS system for vehicle localization and time synchronization \\
    \hline

    Infra
      & LiDAR
      & Velodyne, 32-beam
      & 32 beams; \(360^\circ\) horizontal FOV and \(-30^\circ\) to \(+10^\circ\) vertical FoV; 10\,Hz \\

    Infra
      & LiDAR
      & Ouster, 64-beam
      & 64 beams;  \(360^\circ\) horizontal FOV and \(-11.25^\circ\) to \(0^\circ\) vertical FoV; 10\,Hz \\

    Infra
      & Camera
      & VIVOTEK FE9381-EHV
      & \(1920\times1920\) at 30\,fps; \(180^\circ\) panoramic or \(360^\circ\) surround view \\

    Infra
      & Radar
      & Econolite EVO
      & \(110^\circ\) horizontal FOV and
        \(60^\circ\) angle to ground; 213-274\,m sensing range \\
    \hline

    Hovering UAV
      & Camera
      & DJI Matrice 4 enterprise
      & 20 MP RGB camera with RTK positioning capability \\

    Escort UAV
      & Camera
      & DJI Mavic 3 Classic
      & 20 MP \(4/3\)-inch CMOS camera\\
    \hline
  \end{tabular}

  \vspace{2pt}

\end{table*}

\section{Cooperative Tracking}
\label{sec:supp_tracking}
Table~\ref{tab:tracking} presents the ground-level cooperative tracking benchmarks on AGI-Coop. Detections from each fusion method are associated across frames using AB3DMOT~\cite{ab3dmot} with its default vehicle-tracking parameters and evaluated against ground-truth trajectories at a bird's-eye-view (BEV) IoU threshold of $0.5$. We report multiple object tracking accuracy (MOTA), which penalizes missing and ghost detections, as well as identity switches, and multiple object tracking precision (MOTP), which measures the localization accuracy of matched objects. AMOTA and AMOTP average these metrics across multiple recall thresholds. sAMOTA compensates for expected false negatives at each recall threshold, reducing the influence of missed detections on tracking evaluation. We also report mostly tracked (MT) and mostly lost (ML), representing the percentages of ground-truth trajectories tracked for at least 80\% and less than 20\% of their spans, along with the number of identity switches (IDS).

Across ground-level cooperative settings, V2X generally achieves the strongest tracking performance, demonstrating the benefits of additional sensing agents. For instance, Early Fusion improves AMOTA from 13.67\% under V2V and 21.66\% under V2I to 31.09\% under V2X. Consistent with the detection benchmarks, no single fusion strategy dominates across all tracking metrics. Under V2X, HEAL achieves the highest AMOTA (32.27\%), sAMOTA (77.84\%), and MOTA (66.39\%), along with the lowest ML (15.00\%), while Early Fusion and Late Fusion lead in other metrics.

\begin{table*}[t]
  \centering
  \caption{Ground-level cooperative tracking benchmarks on AGI-Coop. All values are percentages except IDS. Arrows give the preferred direction. The best result per column is in \textbf{bold}.}
  \label{tab:tracking}
  \footnotesize
  \begin{tabular}{@{}ll cccccccc@{}}
    \toprule
    \textbf{Setting} & \textbf{Method} & \textbf{AMOTA}$\uparrow$ & \textbf{AMOTP}$\uparrow$
    & \textbf{sAMOTA}$\uparrow$ & \textbf{MOTA}$\uparrow$ & \textbf{MOTP}$\uparrow$
    & \textbf{MT}$\uparrow$ & \textbf{ML}$\downarrow$ & \textbf{IDS}$\downarrow$ \\
    \midrule
    \multirow{8}{*}{V2V} & Early Fusion & 13.67 & 42.17 & 50.24 & 40.46 & 74.17 & 19.78 & 40.00 & \textbf{3} \\
        & Late Fusion & 14.80 & 47.44 & 52.77 & 42.52 & 73.10 & 28.48 & 26.96 & 28 \\
        & AttFusion$^{a}$ & 5.48 & 32.81 & 32.53 & 23.49 & 71.88 & 9.78 & 66.52 & 20 \\
        & F-Cooper & 8.59 & 37.51 & 39.17 & 28.48 & 70.15 & 13.48 & 50.87 & 35 \\
        & CoBEVT & 8.31 & 35.26 & 38.32 & 27.71 & 72.62 & 11.30 & 54.78 & 55 \\
        & V2X-ViT$^{b}$ & 6.22 & 32.79 & 34.04 & 22.86 & 70.56 & 10.43 & 55.22 & 56 \\
        & CoAlign & 12.80 & 41.79 & 47.97 & 38.94 & 73.56 & 22.83 & 37.83 & 17 \\
        & HEAL & 13.55 & 43.45 & 49.77 & 37.37 & 73.34 & 19.35 & 44.57 & 10 \\
    \midrule
    \multirow{8}{*}{V2I} & Early Fusion & 21.66 & 49.84 & 63.43 & 54.36 & 72.91 & 33.70 & 28.91 & 12 \\
        & Late Fusion & 25.46 & 59.38 & 67.24 & 51.00 & 73.04 & 43.70 & 28.48 & 16 \\
        & AttFusion$^{a}$ & 3.04 & 33.95 & 23.55 & 14.23 & 72.39 & 9.13 & 80.65 & 4 \\
        & F-Cooper & 8.40 & 43.30 & 39.70 & 26.91 & 70.76 & 15.65 & 57.83 & 46 \\
        & CoBEVT & 17.68 & 49.78 & 55.10 & 41.59 & 71.62 & 22.39 & 40.00 & 58 \\
        & V2X-ViT$^{b}$ & 22.53 & 52.95 & 62.93 & 50.50 & 70.80 & 40.43 & 22.39 & 59 \\
        & CoAlign & 27.44 & 58.42 & 71.55 & 57.60 & 74.26 & 45.22 & 25.43 & 11 \\
        & HEAL & 29.16 & 60.47 & 73.79 & 59.96 & 73.36 & 48.70 & 23.26 & 11 \\
    \midrule
    \multirow{8}{*}{V2X} & Early Fusion & 31.09 & 61.39 & 77.09 & 66.05 & \textbf{75.04} & 48.70 & 20.22 & 7 \\
        & Late Fusion & 29.75 & \textbf{64.10} & 73.97 & 59.02 & 73.69 & \textbf{58.48} & 16.96 & 50 \\
        & AttFusion$^{a}$ & $-$0.60 & 21.21 & 14.93 & 10.25 & 71.16 & 2.39 & 83.04 & 7 \\
        & F-Cooper & 17.82 & 50.61 & 55.64 & 40.08 & 70.63 & 24.35 & 38.91 & 108 \\
        & CoBEVT & 14.57 & 45.71 & 49.73 & 34.68 & 70.30 & 18.48 & 42.83 & 87 \\
        & V2X-ViT$^{b}$ & 25.35 & 55.65 & 67.86 & 57.42 & 71.83 & 45.00 & 20.43 & 46 \\
        & CoAlign & 27.78 & 58.06 & 71.95 & 60.61 & 72.99 & 44.57 & 26.30 & 18 \\
        & HEAL & \textbf{32.27} & 62.87 & \textbf{77.84} & \textbf{66.39} & 73.99 & 55.65 & \textbf{15.00} & 12 \\
    \bottomrule
  \end{tabular}
  \parbox{0.98\textwidth}{\scriptsize
  $^{a}$AttFusion suffers from attention collapse onto the ego vehicle due to its parameter-free attention mechanism and our separate-encoder implementation, which limit gradient updates to collaborating agents.
  $^{b}$With the infrastructure-agent flag of the original V2X-ViT}
\end{table*}

Table~\ref{tab:uav_tracking} extends the analysis to air-ground cooperative tracking using AB3DMOT on the detections reported in Table~3 of the main paper. Parentheses indicate gains over the corresponding ground-only configurations, while escort-UAV tracking is evaluated within a smaller $[-55.2, 55.2]$~meter window along both axes. Overall, UAV observations improve tracking, particularly with the hovering UAV. However, hovering UAV only perception achieves higher AMOTA (78.64\%) than all late fusion cooperative settings (59.14--66.94\%), despite the latter achieving better trajectory coverage under some settings. This suggests that additional ground detections may introduce false positives or association errors that reduce overall tracking accuracy. Moreover, the modality imbalance identified in intermediate fusion also affects tracking, as VVFormer's AMOTA with the hovering UAV drops from 46.38\% under V2U to 13.30\% under V2V2U, consistent with the diminished contribution of aerial imagery when additional LiDAR agents are introduced.

\begin{table*}[t]
  \centering
  \caption{Air-ground cooperative tracking benchmarks on AGI-Coop. Parentheses indicate gains over the corresponding ground-only configurations. \textbf{bold} indicates the best result in each column. -- denotes not applicable.}
  \label{tab:uav_tracking}
  \footnotesize
  \begin{tabular}{@{}l lll lll@{}}
    \toprule
    \multirow{2}{*}{\textbf{Cooperative Agents}} & \multicolumn{3}{c}{\textbf{Late Fusion}} & \multicolumn{3}{c}{\textbf{Intermediate Fusion (VVFormer)}} \\
    \cmidrule(lr){2-4} \cmidrule(lr){5-7}
    & \textbf{AMOTA}$\uparrow$ & \textbf{MT}$\uparrow$ & \textbf{ML}$\downarrow$ & \textbf{AMOTA}$\uparrow$ & \textbf{MT}$\uparrow$ & \textbf{ML}$\downarrow$ \\
    \midrule
    \multicolumn{7}{@{}l}{\textit{Escort UAV}} \\
    UAV only & 15.19 & 9.37 & 51.39 & -- & -- & -- \\
    V2U (Veh.~\uppercase\expandafter{\romannumeral 1} + UAV) & 15.09 \textcolor{gray}{\scriptsize(+6.6)} & 17.22 \textcolor{gray}{\scriptsize(+5.6)} & 34.94 \textcolor{gray}{\scriptsize($-$18.2)} & 12.01 \textcolor{gray}{\scriptsize($-$0.3)} & 16.46 \textcolor{gray}{\scriptsize(+0.0)} & 52.91 \textcolor{gray}{\scriptsize(+1.3)} \\
    V2V2U (Veh.~\uppercase\expandafter{\romannumeral 1} + Veh.~\uppercase\expandafter{\romannumeral 2} + UAV) & 27.55 \textcolor{gray}{\scriptsize(+3.1)} & 46.33 \textcolor{gray}{\scriptsize(+5.3)} & 13.42 \textcolor{gray}{\scriptsize($-$6.6)} & 19.09 \textcolor{gray}{\scriptsize(+1.3)} & 28.61 \textcolor{gray}{\scriptsize($-$1.8)} & 29.62 \textcolor{gray}{\scriptsize(+2.8)} \\
    V2I2U (Veh.~\uppercase\expandafter{\romannumeral 1} + Infra. + UAV) & 33.06 \textcolor{gray}{\scriptsize(+4.4)} & 56.96 \textcolor{gray}{\scriptsize(+9.9)} & 16.46 \textcolor{gray}{\scriptsize($-$8.9)} & 34.20 \textcolor{gray}{\scriptsize(+1.9)} & 54.68 \textcolor{gray}{\scriptsize(+4.0)} & 16.46 \textcolor{gray}{\scriptsize($-$2.3)} \\
    V2X+UAV (Veh.~\uppercase\expandafter{\romannumeral 1} + Veh.~\uppercase\expandafter{\romannumeral 2} + Infra. + UAV) & \textbf{37.67} \textcolor{gray}{\scriptsize(+2.9)} & \textbf{68.35} \textcolor{gray}{\scriptsize(+5.1)} & \textbf{8.10} \textcolor{gray}{\scriptsize($-$3.8)} & \textbf{36.43} \textcolor{gray}{\scriptsize(+4.1)} & \textbf{56.71} \textcolor{gray}{\scriptsize(+3.3)} & \textbf{13.67} \textcolor{gray}{\scriptsize($-$2.3)} \\
    \midrule
    \multicolumn{7}{@{}l}{\textit{Hovering UAV}} \\
    UAV only & \textbf{78.64} & 79.57 & 9.78 & -- & -- & -- \\
    V2U (Veh.~\uppercase\expandafter{\romannumeral 1} + UAV) & 66.94 \textcolor{gray}{\scriptsize(+63.1)} & 77.39 \textcolor{gray}{\scriptsize(+69.6)} & 12.39 \textcolor{gray}{\scriptsize($-$53.5)} & \textbf{46.38} \textcolor{gray}{\scriptsize(+38.9)} & \textbf{86.30} \textcolor{gray}{\scriptsize(+74.6)} & \textbf{6.96} \textcolor{gray}{\scriptsize($-$56.7)} \\
    V2V2U (Veh.~\uppercase\expandafter{\romannumeral 1} + Veh.~\uppercase\expandafter{\romannumeral 2} + UAV) & 62.29 \textcolor{gray}{\scriptsize(+47.5)} & 82.61 \textcolor{gray}{\scriptsize(+54.1)} & 8.91 \textcolor{gray}{\scriptsize($-$18.1)} & 13.30 \textcolor{gray}{\scriptsize(+1.2)} & 24.35 \textcolor{gray}{\scriptsize(+0.9)} & 32.17 \textcolor{gray}{\scriptsize($-$2.6)} \\
    V2I2U (Veh.~\uppercase\expandafter{\romannumeral 1} + Infra. + UAV) & 60.54 \textcolor{gray}{\scriptsize(+35.1)} & 83.91 \textcolor{gray}{\scriptsize(+40.2)} & 9.78 \textcolor{gray}{\scriptsize($-$18.7)} & 28.27 \textcolor{gray}{\scriptsize(+1.8)} & 49.57 \textcolor{gray}{\scriptsize(+6.1)} & 23.70 \textcolor{gray}{\scriptsize($-$0.2)} \\
    V2X+UAV (Veh.~\uppercase\expandafter{\romannumeral 1} + Veh.~\uppercase\expandafter{\romannumeral 2} + Infra. + UAV) & 59.14 \textcolor{gray}{\scriptsize(+29.4)} & \textbf{87.39} \textcolor{gray}{\scriptsize(+28.9)} & \textbf{6.09} \textcolor{gray}{\scriptsize($-$10.9)} & 28.22 \textcolor{gray}{\scriptsize(+1.8)} & 48.70 \textcolor{gray}{\scriptsize(+2.0)} & 18.04 \textcolor{gray}{\scriptsize($-$2.4)} \\
    \bottomrule
  \end{tabular}
\end{table*}

\section{Modality Imbalance}
\label{sec:supp_vvformer}

Table~3 of the main paper shows that VVFormer benefits substantially from hovering-UAV imagery under ego-only perception, improving BEV AP@0.5 by 56.3 points. However, the gains drop to only 2.1, 2.6, and 3.3 points under V2V2U, V2I2U, and V2X+UAV, respectively. This suggests modality imbalance, where ground LiDAR features may dominate fusion due to their more explicit geometric information. VVFormer's hard selection of cooperating sensing agent at each BEV location further restricts gradient propagation to the selected features, potentially limiting the contribution of UAV imagery. As discussed in the main paper, one possible solution is to merge point clouds of ground agents before feature extraction, leaving the UAV as the sole candidate for partner selection and eliminating modality competition. Table~\ref{tab:modality_imbalance} presents the complete results of this approach, achieving BEV AP@0.5 of 93.33\%, 90.24\%, and 92.26\% under the three configurations, with improvements of 43.5, 17.7, and 18.8 points over the original separate configurations, while UAV imagery contributes gains of 43.8, 20.7, and 15.5 points over the corresponding merged LiDAR only baselines.

\begin{table*}[t]
  \centering
  \caption{Effect of merging ground LiDAR point clouds on VVFormer performance evaluated using BEV AP. Parentheses indicate gains over the corresponding LiDAR-only baselines. \textbf{bold} indicates the best result in each column.}
  \label{tab:modality_imbalance}
  \begin{adjustbox}{width=\textwidth}
  \begin{tabular}{@{}l lll lll lll@{}}
    \toprule
    \multirow{2}{*}{\textbf{LiDAR Input}}
    & \multicolumn{3}{c}{\textbf{Veh.~I + Veh.~II}}
    & \multicolumn{3}{c}{\textbf{Veh.~I + Infra.}}
    & \multicolumn{3}{c}{\textbf{Veh.~I + Veh.~II + Infra.}} \\
    \cmidrule(lr){2-4} \cmidrule(lr){5-7} \cmidrule(lr){8-10}
    & \textbf{AP@0.3} & \textbf{AP@0.5} & \textbf{AP@0.7}
    & \textbf{AP@0.3} & \textbf{AP@0.5} & \textbf{AP@0.7}
    & \textbf{AP@0.3} & \textbf{AP@0.5} & \textbf{AP@0.7} \\
    \midrule
    \multicolumn{10}{@{}l}{\textit{Hovering UAV}} \\

    Separate maps (released)
    & 55.86 \textcolor{gray}{\scriptsize(+2.5)}
    & 49.86 \textcolor{gray}{\scriptsize(+2.1)}
    & 25.12 \textcolor{gray}{\scriptsize(+0.8)}
    & 76.85 \textcolor{gray}{\scriptsize(+3.0)}
    & 72.58 \textcolor{gray}{\scriptsize(+2.6)}
    & 40.03 \textcolor{gray}{\scriptsize($-$0.3)}
    & 78.44 \textcolor{gray}{\scriptsize(+4.4)}
    & 73.46 \textcolor{gray}{\scriptsize(+3.3)}
    & 43.46 \textcolor{gray}{\scriptsize(+2.9)} \\

    Merged LiDAR input
    & \textbf{95.61} \textcolor{gray}{\scriptsize(+39.7)}
    & \textbf{93.33} \textcolor{gray}{\scriptsize(+43.8)}
    & \textbf{64.75} \textcolor{gray}{\scriptsize(+37.6)}
    & \textbf{92.85} \textcolor{gray}{\scriptsize(+20.0)}
    & \textbf{90.24} \textcolor{gray}{\scriptsize(+20.7)}
    & \textbf{59.04} \textcolor{gray}{\scriptsize(+17.9)}
    & \textbf{94.67} \textcolor{gray}{\scriptsize(+15.5)}
    & \textbf{92.26} \textcolor{gray}{\scriptsize(+15.5)}
    & \textbf{65.26} \textcolor{gray}{\scriptsize(+16.8)} \\
    \bottomrule
  \end{tabular}
  \end{adjustbox}
\end{table*}

\begin{figure*}[t]
  \centering
  \includegraphics[width=1\textwidth]{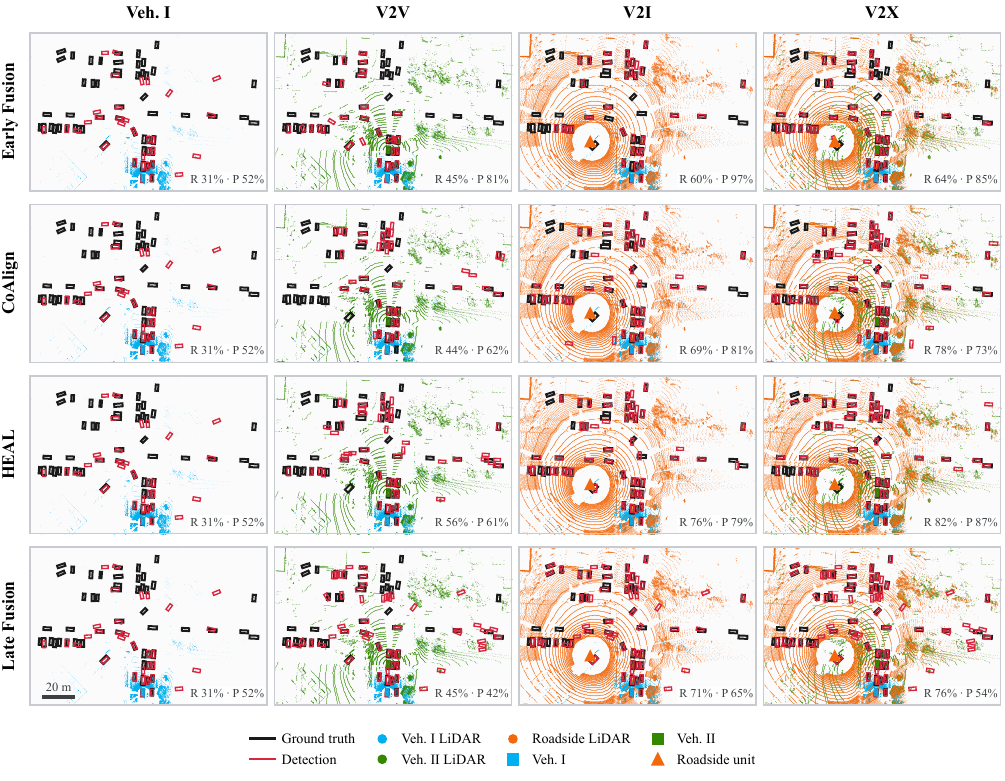}
  \caption{Qualitative comparison of ground-level CP. The label in each panel gives the recall (R) and precision (P) of the predicted boxes at BEV IoU~0.5.}
  \label{fig:supp_qual_ground}
\end{figure*}

\begin{figure*}[t]
  \centering
  \includegraphics[width=1\textwidth]{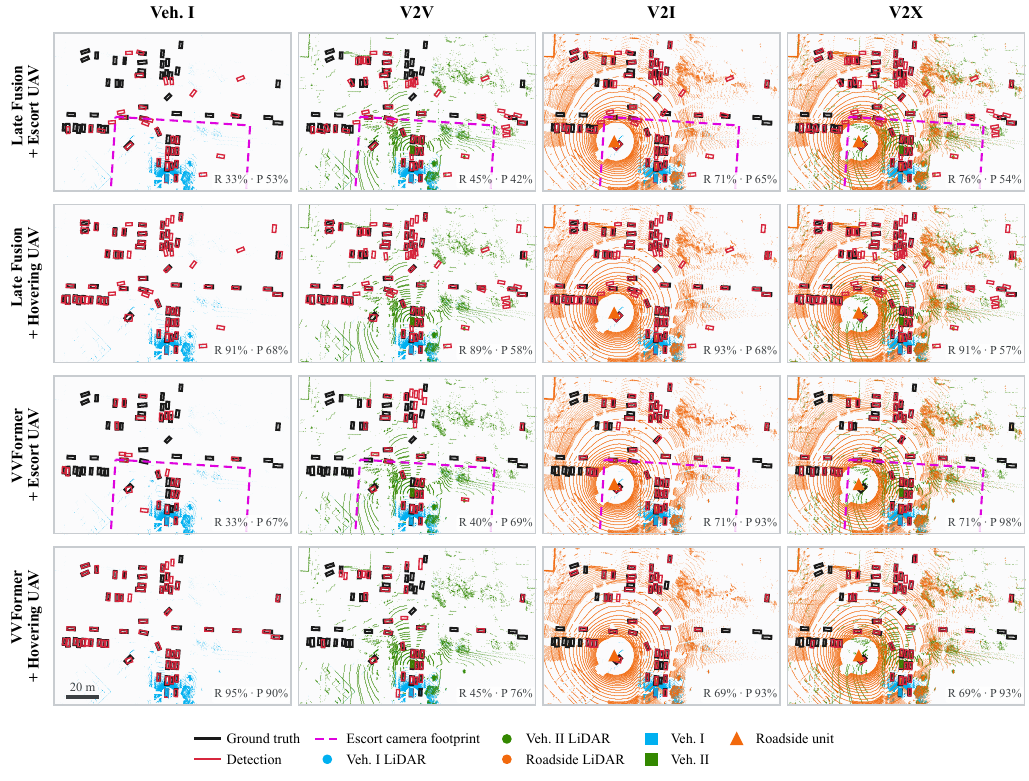}
  \caption{Qualitative comparison of air-ground CP. The label in each panel gives the recall (R) and precision (P) of the predicted boxes at BEV IoU~0.5. The dashed outline in the escort rows is the ground footprint of the escort camera.}
  \label{fig:supp_qual_uav}
\end{figure*}

\section{Qualitative Results for All Configurations}
\label{sec:supp_qual}

Figures~\ref{fig:supp_qual_ground} and~\ref{fig:supp_qual_uav} present qualitative comparisons of all ground-level and air-ground CP configurations on the same test frame as Figure~4 of the main paper. Ground-level results demonstrate the benefits of roadside infrastructure in recovering vehicles missed by vehicle-only perception, while late fusion generally produces more false positives. For air-ground cooperation, the escort UAV provides limited additional coverage due to its overlap with ground sensing, whereas the hovering UAV substantially improves recall. VVFormer further demonstrates the benefits of UAV imagery under ego-only cooperation, although its contribution diminishes when additional LiDAR agents are introduced due to the modality imbalance problem.

%% file: main.bib
@inproceedings{opv2v,
  title={{OPV2V}: An Open Benchmark Dataset and Fusion Pipeline for Perception with Vehicle-to-Vehicle Communication},
  author={Xu, Runsheng and Xiang, Hao and Xia, Xin and Han, Xu and Li, Jinlong and Ma, Jiaqi},
  booktitle={2022 International Conference on Robotics and Automation (ICRA)},
  year={2022},
  doi={10.1109/ICRA46639.2022.9812038}
}

@article{v2xsim,
  title={{V2X-Sim}: Multi-Agent Collaborative Perception Dataset and Benchmark for Autonomous Driving},
  author={Li, Yiming and Ma, Dekun and An, Ziyan and Wang, Zixun and Zhong, Yiqi and Chen, Siheng and Feng, Chen},
  journal={IEEE Robotics and Automation Letters},
  volume={7},
  number={4},
  pages={10914--10921},
  year={2022},
  doi={10.1109/LRA.2022.3192802}
}

@inproceedings{v2xvit,
  title={{V2X-ViT}: Vehicle-to-Everything Cooperative Perception with Vision Transformer},
  author={Xu, Runsheng and Xiang, Hao and Tu, Zhengzhong and Xia, Xin and Yang, Ming-Hsuan and Ma, Jiaqi},
  booktitle={European Conference on Computer Vision (ECCV)},
  pages={107--124},
  year={2022},
  doi={10.1007/978-3-031-19842-7_7}
}

@inproceedings{v2v4real,
  title={{V2V4Real}: A Real-World Large-Scale Dataset for Vehicle-to-Vehicle Cooperative Perception},
  author={Xu, Runsheng and Xia, Xin and Li, Jinlong and Li, Hanzhao and Zhang, Shuo and Tu, Zhengzhong and Meng, Zonglin and Xiang, Hao and Dong, Xiaoyu and Song, Rui and Yu, Hongkai and Zhou, Bolei and Ma, Jiaqi},
  booktitle={Proceedings of the IEEE/CVF Conference on Computer Vision and Pattern Recognition (CVPR)},
  pages={13712--13722},
  year={2023}
}

@inproceedings{dairv2x,
  title={{DAIR-V2X}: A Large-Scale Dataset for Vehicle-Infrastructure Cooperative {3D} Object Detection},
  author={Yu, Haibao and Luo, Yizhen and Shu, Mao and Huo, Yiyi and Yang, Zebang and Shi, Yifeng and Guo, Zhenglong and Li, Hanyu and Hu, Xing and Yuan, Jirui and Nie, Zaiqing},
  booktitle={Proceedings of the IEEE/CVF Conference on Computer Vision and Pattern Recognition (CVPR)},
  pages={21361--21370},
  year={2022}
}

@inproceedings{v2xseq,
  title={{V2X-Seq}: A Large-Scale Sequential Dataset for Vehicle-Infrastructure Cooperative Perception and Forecasting},
  author={Yu, Haibao and Yang, Wenxian and Ruan, Hongzhi and Yang, Zhenwei and Tang, Yingjuan and Gao, Xu and Hao, Xin and Shi, Yifeng and Pan, Yifeng and Sun, Ning and Song, Juan and Yuan, Jirui and Luo, Ping and Nie, Zaiqing},
  booktitle={Proceedings of the IEEE/CVF Conference on Computer Vision and Pattern Recognition (CVPR)},
  pages={5486--5495},
  year={2023}
}

@inproceedings{tumtrafv2x,
  title={{TUMTraf V2X} Cooperative Perception Dataset},
  author={Zimmer, Walter and Wardana, Gerhard Arya and Sritharan, Suren and Zhou, Xingcheng and Song, Rui and Knoll, Alois C.},
  booktitle={Proceedings of the IEEE/CVF Conference on Computer Vision and Pattern Recognition (CVPR)},
  pages={22668--22677},
  year={2024}
}

@inproceedings{rcooper,
  title={{RCooper}: A Real-World Large-Scale Dataset for Roadside Cooperative Perception},
  author={Hao, Ruiyang and Fan, Siqi and Dai, Yingru and Zhang, Zhenlin and Li, Chenxi and Wang, Yuntian and Yu, Haibao and Yang, Wenxian and Yuan, Jirui and Nie, Zaiqing},
  booktitle={Proceedings of the IEEE/CVF Conference on Computer Vision and Pattern Recognition (CVPR)},
  pages={22347--22357},
  year={2024}
}

@inproceedings{v2xreal,
  title={{V2X-Real}: A Large-Scale Dataset for Vehicle-to-Everything Cooperative Perception},
  author={Xiang, Hao and Zheng, Zhaoliang and Xia, Xin and Xu, Runsheng and Gao, Letian and Zhou, Zewei and Han, Xu and Ji, Xinkai and Li, Mingxi and Meng, Zonglin and Jin, Li and Lei, Mingyue and Ma, Zhaoyang and He, Zihang and Ma, Haoxuan and Yuan, Yunshuang and Zhao, Yingqian and Ma, Jiaqi},
  booktitle={European Conference on Computer Vision (ECCV)},
  pages={455--470},
  year={2024},
  doi={10.1007/978-3-031-72943-0_26}
}

@inproceedings{v2xradar,
  title={{V2X-Radar}: A Multi-Modal Dataset with {4D} Radar for Cooperative Perception},
  author={Yang, Lei and Zhang, Xinyu and Li, Jun and Wang, Chen and Ma, Jiaqi and Song, Zhiying and Zhao, Tong and Song, Ziying and Wang, Li and Zhou, Mo and Shen, Yang and Wu, Kai and Lv, Chen},
  booktitle={Advances in Neural Information Processing Systems},
  volume={38},
  year={2025}
}

@inproceedings{highd,
  title={The {highD} Dataset: A Drone Dataset of Naturalistic Vehicle Trajectories on German Highways for Validation of Highly Automated Driving Systems},
  author={Krajewski, Robert and Bock, Julian and Kloeker, Laurent and Eckstein, Lutz},
  booktitle={2018 21st International Conference on Intelligent Transportation Systems (ITSC)},
  pages={2118--2125},
  year={2018}
}

@article{citysim,
  title={{CitySim}: A Drone-Based Vehicle Trajectory Dataset for Safety-Oriented Research and Digital Twins},
  author={Zheng, Ou and Abdel-Aty, Mohamed and Yue, Lishengsa and Abdelraouf, Amr and Wang, Zijin and Mahmoud, Nada},
  journal={Transportation Research Record},
  volume={2678},
  number={4},
  pages={606--621},
  year={2024},
  doi={10.1177/03611981231185768}
}

@inproceedings{ind,
  title={The {inD} Dataset: A Drone Dataset of Naturalistic Road User Trajectories at German Intersections},
  author={Bock, Julian and Krajewski, Robert and Moers, Tobias and Runde, Steffen and Vater, Lennart and Eckstein, Lutz},
  booktitle={2020 IEEE Intelligent Vehicles Symposium (IV)},
  pages={1929--1934},
  year={2020}
}

@inproceedings{exid,
  title={The {exiD} Dataset: A Real-World Trajectory Dataset of Highly Interactive Highway Scenarios in Germany},
  author={Moers, Tobias and Vater, Lennart and Krajewski, Robert and Bock, Julian and Zlocki, Adrian and Eckstein, Lutz},
  booktitle={2022 IEEE Intelligent Vehicles Symposium (IV)},
  pages={958--964},
  year={2022}
}

@inproceedings{round,
  title={The {rounD} Dataset: A Drone Dataset of Road User Trajectories at Roundabouts in Germany},
  author={Krajewski, Robert and Moers, Tobias and Bock, Julian and Vater, Lennart and Eckstein, Lutz},
  booktitle={2020 IEEE 23rd International Conference on Intelligent Transportation Systems (ITSC)},
  pages={1--6},
  year={2020}
}

@article{wang2025avcpnet,
  title={{AVCPNet}: An {AAV}-Vehicle Collaborative Perception Network for {3-D} Object Detection},
  author={Wang, Yuchao and Wang, Zhirui and Cheng, Peirui and Tian, Pengju and Yuan, Ziyang and Tian, Jing and Wang, Wensheng and Zhao, Liangjin},
  journal={IEEE Transactions on Geoscience and Remote Sensing},
  volume={63},
  pages={1--16},
  year={2025},
  doi={10.1109/TGRS.2025.3546669}
}

@inproceedings{wang2026griffin,
  title={{Griffin}: Aerial-Ground Cooperative Detection and Tracking Dataset and Benchmark},
  author={Wang, Jiahao and Cao, Xiangyu and Zhong, Jiaru and Zhang, Yuner and Han, Zeyu and Yu, Haibao and Zhang, Chuang and He, Lei and Xu, Shaobing and Wang, Jianqiang},
  booktitle={Proceedings of the AAAI Conference on Artificial Intelligence},
  volume={40},
  number={12},
  pages={9867--9875},
  year={2026},
  doi={10.1609/aaai.v40i12.37951}
}

@inproceedings{hou2026agc,
  title={{AGC-Drive}: A Large-Scale Dataset for Real-World Aerial-Ground Collaboration in Driving Scenarios},
  author={Hou, Yunhao and Zou, Bochao and Zhang, Min and Chen, Ran and Yang, Shangdong and Zhang, Yanmei and Zhuo, Junbao and Chen, Siheng and Chen, Jiansheng and Ma, Huimin},
  booktitle={Advances in Neural Information Processing Systems},
  volume={38},
  year={2025}
}

@inproceedings{li2026v2u4real,
  title={{V2U4Real}: A Real-World Large-Scale Dataset for Vehicle-to-{UAV} Cooperative Perception},
  author={Li, Weijia and Xiang, Haoen and Wang, Tianxu and Wu, Shuaibing and Xia, Qiming and Wang, Cheng and Wen, Chenglu},
  booktitle={Proceedings of the IEEE/CVF Conference on Computer Vision and Pattern Recognition (CVPR)},
  pages={4728--4737},
  year={2026}
}

@article{gao2025airv2x,
  title={{AirV2X}: Unified Air-Ground Vehicle-to-Everything Collaboration},
  author={Gao, Xiangbo and Wu, Yuheng and Yang, Fengze and Luo, Xuewen and Wu, Keshu and Chen, Xinghao and Wang, Yuping and Liu, Chenxi and Zhou, Yang and Tu, Zhengzhong},
  journal={arXiv preprint arXiv:2506.19283},
  year={2025},
  eprint={2506.19283},
  archivePrefix={arXiv}
}

@article{wu2026opencood,
  title={{OpenCOOD-Air}: Prompting Heterogeneous Ground-Air Collaborative Perception with Spatial Conversion and Offset Prediction},
  author={Wu, Xianke and Bai, Songlin and Li, Chengxiang and Luo, Zhiyao and Tian, Yulin and Zhu, Fenghua and Lv, Yisheng and Tian, Yonglin},
  journal={arXiv preprint arXiv:2603.13919},
  year={2026},
  eprint={2603.13919},
  archivePrefix={arXiv}
}

@inproceedings{v2vnet,
  title={{V2VNet}: Vehicle-to-Vehicle Communication for Joint Perception and Prediction},
  author={Wang, Tsun-Hsuan and Manivasagam, Sivabalan and Liang, Ming and Yang, Bin and Zeng, Wenyuan and Urtasun, Raquel},
  booktitle={European Conference on Computer Vision (ECCV)},
  pages={605--621},
  year={2020},
  doi={10.1007/978-3-030-58536-5_36}
}

@inproceedings{cobevt,
  title={{CoBEVT}: Cooperative Bird's Eye View Semantic Segmentation with Sparse Transformers},
  author={Xu, Runsheng and Tu, Zhengzhong and Xiang, Hao and Shao, Wei and Zhou, Bolei and Ma, Jiaqi},
  booktitle={Proceedings of the 6th Conference on Robot Learning (CoRL)},
  series={Proceedings of Machine Learning Research},
  volume={205},
  pages={989--1000},
  year={2023},
  publisher={PMLR},
  url={https://proceedings.mlr.press/v205/xu23a.html}
}

@inproceedings{coalign,
  title={Robust Collaborative {3D} Object Detection in Presence of Pose Errors},
  author={Lu, Yifan and Li, Quanhao and Liu, Baoan and Dianati, Mehrdad and Feng, Chen and Chen, Siheng and Wang, Yanfeng},
  booktitle={2023 IEEE International Conference on Robotics and Automation (ICRA)},
  pages={4812--4818},
  year={2023},
  doi={10.1109/ICRA48891.2023.10160546}
}

@inproceedings{heal,
  title={An Extensible Framework for Open Heterogeneous Collaborative Perception},
  author={Lu, Yifan and Hu, Yue and Zhong, Yiqi and Wang, Dequan and Wang, Yanfeng and Chen, Siheng},
  booktitle={International Conference on Learning Representations (ICLR)},
  year={2024}
}

@inproceedings{stamp,
  title={{STAMP}: Scalable Task- and Model-Agnostic Collaborative Perception},
  author={Gao, Xiangbo and Xu, Runsheng and Li, Jiachen and Wang, Ziran and Fan, Zhiwen and Tu, Zhengzhong},
  booktitle={International Conference on Learning Representations (ICLR)},
  year={2025}
}

@inproceedings{where2comm,
  title={{Where2comm}: Communication-Efficient Collaborative Perception via Spatial Confidence Maps},
  author={Hu, Yue and Fang, Shaoheng and Lei, Zixing and Zhong, Yiqi and Chen, Siheng},
  booktitle={Advances in Neural Information Processing Systems},
  volume={35},
  pages={4874--4886},
  year={2022}
}

@article{catsv2v,
  title={{CATS-V2V}: A Real-World Vehicle-to-Vehicle Cooperative Perception Dataset with Complex Adverse Traffic Scenarios},
  author={Li, Hangyu and Cao, Bofeng and Liang, Zhaohui and Li, Wuzhen and Oh, Juyoung and Chen, Yuxuan and Liang, Shixiao and Zhou, Hang and Ma, Chengyuan and Liu, Jiaxi and Li, Zheng and Zhang, Peng and Long, Keke and Liu, Maolin and Jiang, Jackson and Yu, Chunlei and Liu, Shengxiang and Yu, Hongkai and Li, Xiaopeng},
  journal={arXiv preprint arXiv:2511.11168},
  year={2025},
  eprint={2511.11168},
  archivePrefix={arXiv}
}

@techreport{tscan,
  title={{TScan}: Stationary {LiDAR} for Traffic and Safety Studies---Object Detection and Tracking},
  author={Tarko, Andrew P. and Ariyur, Kartik B. and Romero, Mario A. and Bandaru, Vamsi K. and Lizarazo, Cristhian G.},
  institution={Purdue University Joint Transportation Research Program},
  number={FHWA/IN/JTRP-2016/24},
  year={2016},
  url={https://rosap.ntl.bts.gov/view/dot/31995}
}

@article{fastlio2,
  title={{FAST-LIO2}: Fast Direct {LiDAR}-Inertial Odometry},
  author={Xu, Wei and Cai, Yixi and He, Dongjiao and Lin, Jiarong and Zhang, Fu},
  journal={IEEE Transactions on Robotics},
  volume={38},
  number={4},
  pages={2053--2073},
  year={2022},
  doi={10.1109/TRO.2022.3141876}
}

@inproceedings{besl1992icp,
  title={Method for Registration of {3-D} Shapes},
  author={Besl, Paul J. and McKay, Neil D.},
  booktitle={Sensor Fusion IV: Control Paradigms and Data Structures},
  volume={1611},
  pages={586--606},
  year={1992},
  organization={SPIE},
  doi={10.1117/12.57955}
}

@article{fonod2025advanced,
  title={Advanced Computer Vision for Extracting Georeferenced Vehicle Trajectories from Drone Imagery},
  author={Fonod, Robert and Cho, Haechan and Yeo, Hwasoo and Geroliminis, Nikolas},
  journal={Transportation Research Part C: Emerging Technologies},
  volume={178},
  pages={105205},
  year={2025},
  doi={10.1016/j.trc.2025.105205}
}

@misc{jocher2023ultralytics,
  title={{Ultralytics YOLO}},
  author={Jocher, Glenn and Qiu, Jing and Chaurasia, Ayush},
  year={2024},
  howpublished={Zenodo, software release v8.3.15},
  doi={10.5281/zenodo.13942966},
  url={https://doi.org/10.5281/zenodo.13942966}
}

@article{aharon2022bot,
  title={{BoT-SORT}: Robust Associations Multi-Pedestrian Tracking},
  author={Aharon, Nir and Orfaig, Roy and Bobrovsky, Ben-Zion},
  journal={arXiv preprint arXiv:2206.14651},
  year={2022},
  eprint={2206.14651},
  archivePrefix={arXiv}
}

@article{umeyama1991least,
  title={Least-Squares Estimation of Transformation Parameters between Two Point Patterns},
  author={Umeyama, Shinji},
  journal={IEEE Transactions on Pattern Analysis and Machine Intelligence},
  volume={13},
  number={4},
  pages={376--380},
  year={1991}
}

@inproceedings{zhu2026vvsim,
  title={VVSim: A Large-Scale Aerial-Ground Dataset and Benchmark for Cooperative Perception},
  author={Zhu, Zengle and Li, Zhen and Huai, Tianyi and Li, Tianshun and Xu, Zihang and Yang, Liuqing and Zhang, Rongqing and Zheng, Xinhu},
  booktitle={European Conference on Computer Vision},
  pages={583--599},
  year={2026},
  organization={Springer}
}

@article{zhu2026drones,
  title={Drones as Annotators: Amodal 3D Auto-Labeling for Ground LiDAR with Aerial Priors},
  author={Zhu, Tianheng and Wang, Zhenhao and Feng, Yiheng},
  journal={arXiv preprint arXiv:2609.06819},
  year={2026}
}

@inproceedings{ab3dmot,
  title     = {{3D} Multi-Object Tracking: A Baseline and New Evaluation Metrics},
  author    = {Weng, Xinshuo and Wang, Jianren and Held, David and Kitani, Kris},
  booktitle = {Proc. IEEE/RSJ Int. Conf. Intell. Robots Syst. (IROS)},
  year      = {2020}
}
